\pdfoutput=1
\documentclass{article}

\usepackage[english]{babel}

\usepackage[letterpaper,top=2cm,bottom=2cm,left=3cm,right=3cm,marginparwidth=1.75cm]{geometry}

\usepackage[utf8]{inputenc}
\usepackage{amsmath}
\usepackage{amsfonts}
\usepackage{amssymb}
\usepackage{graphicx}
\usepackage{booktabs}
\usepackage[authoryear,round,sort]{natbib}
\let\cite\citep

\usepackage[colorlinks=true, allcolors=blue]{hyperref}

\NewDocumentCommand{\inlineicon}{m}{%
  \raisebox{-0.2\height}{\includegraphics[height=1em]{#1}}%
}

\title{Inductive Biases in Natural Systems}

\author{Michael J. Tarr\\
Carnegie Mellon University\\
\texttt{michaeltarr@cmu.edu}\\
ORCID: \href{https://orcid.org/0000-0003-4724-1744}{0000-0003-4724-1744}}

\begin{document}
\maketitle

\begin{abstract}

Contemporary AI has achieved remarkable progress through scale and empirical trial and error, yet this paradigm leaves models to learn computational solutions from scratch for problems that evolution has already solved. Natural intelligence takes a different path, distilling evolutionary adaptations into genetically encoded inductive biases that shape neural architecture and guide experience-dependent learning. Here, I examine four biological forms of inductive bias and their implications for artificial systems: (1) modular organization that partitions computation into specialized subsystems; (2) sensory pathways that compress and encode behaviorally relevant signals; (3) local and long-range connectivity that organizes spatial maps and routes information to downstream task-specific systems; and (4) developmental trajectories that progressively sequence inputs and learning objectives. While scale remains central to contemporary AI, diminishing returns, data-limited domains, and pressures for efficiency and generalization are pushing the field toward biologically aligned designs. Accelerating this convergence with theory-driven inductive biases grounded in neuroscience, cognitive science, and classical AI offers a way to shortcut evolution, providing a stronger foundation on which learning and scale can build.

\end{abstract}

\vspace{.5in}

\section{Introduction}
\label{sec:intro}

\begin{quote}
\small ``In 1965, the Russian mathematician Alexander Kronrod said, `Chess is the Drosophila of artificial intelligence.' However, computer chess has developed much as genetics might have if the geneticists had concentrated their efforts starting in 1910 on breeding racing Drosophila. We would have some science, but mainly we would have very fast fruit flies.''\\
-- John McCarthy~\citeyearpar{mccarthy_ai_1997}
\end{quote}

Modern neuroscientific, psychological, and cognitive science theories seek to specify the mechanistic principles that underlie computation and representation within specific domains and tasks~\cite{Marr1982}. Within the framework of contemporary AI, these theories characterize the \textit{inductive biases} of the mind and brain: built-in constraints that guide how information is processed, represented, and learned. Under this view, biological inductive biases are adaptations selected for solving ecologically relevant computational problems. However, this adaptive process is ``blind'' in that inductive biases only arise due to random variation across individuals. Yet, over the immense span of evolutionary time and massively parallel genetic variation instantiated in individuals within a species, such biases are selectively retained as they improve each organism's ability to learn about, interact with, and act adaptively in their environment. This evolutionary persistence reflects the effectiveness of these biases in enabling individuals to solve these tasks and, ultimately, survive and reproduce. \textit{Thus, theories of natural intelligence constitute an extensive body of knowledge on successful inductive biases that enable efficient learning and robust performance across a broad spectrum of tasks.}

Inductive biases are intrinsic to any system that learns. Moreover, artificial systems have sometimes been informed by this knowledge to good effect. Classic computer vision's theoretical pillars (signal processing, physical models, and projective/solid geometry) drew on an understanding of biological vision. For example, the response properties of early visual neurons~\cite{Hubel1959} inspired both formal theories of edge detection~\cite{marr_theory_1980} and subsequent engineering solutions that led to higher performing systems~\cite{canny_computational_1986}. Similarly, early AI reasoning systems~\cite{newell1958elements,mccarthy1959programs,minsky1961steps} were motivated by human psychology. More recently, the ``deep'' architecture of modern neural networks (``DNNs'') was patterned on the hierarchical structure of mammalian visual cortex~\cite{hubel_receptive_1962,LeCun2015} and the convolutional and pooling layers of convolutional neural networks (``CNNs''), from the Neocognitron~\cite{fukushimaNeocognitronSelfOrganizing1980} through LeNet-5~\cite{LeCun1998} and AlexNet~\cite{krizhevsky2012imagenet}, were informed by the functional properties of neurons in primary visual cortex~\cite{Hubel1959}. However, somewhat ironically, newer model architectures that typically enable higher overall performance~\cite{transformers2017} have moved away from these biologically inspired inductive biases. In particular, convolutions encode a strong spatial inductive bias (locality, translation equivariance), while Transformers encode no inherent spatial bias, instead learning relationships dynamically via attention weights.

\begin{figure}[htbp]
    \centering
    \includegraphics[width=1.0 \textwidth]{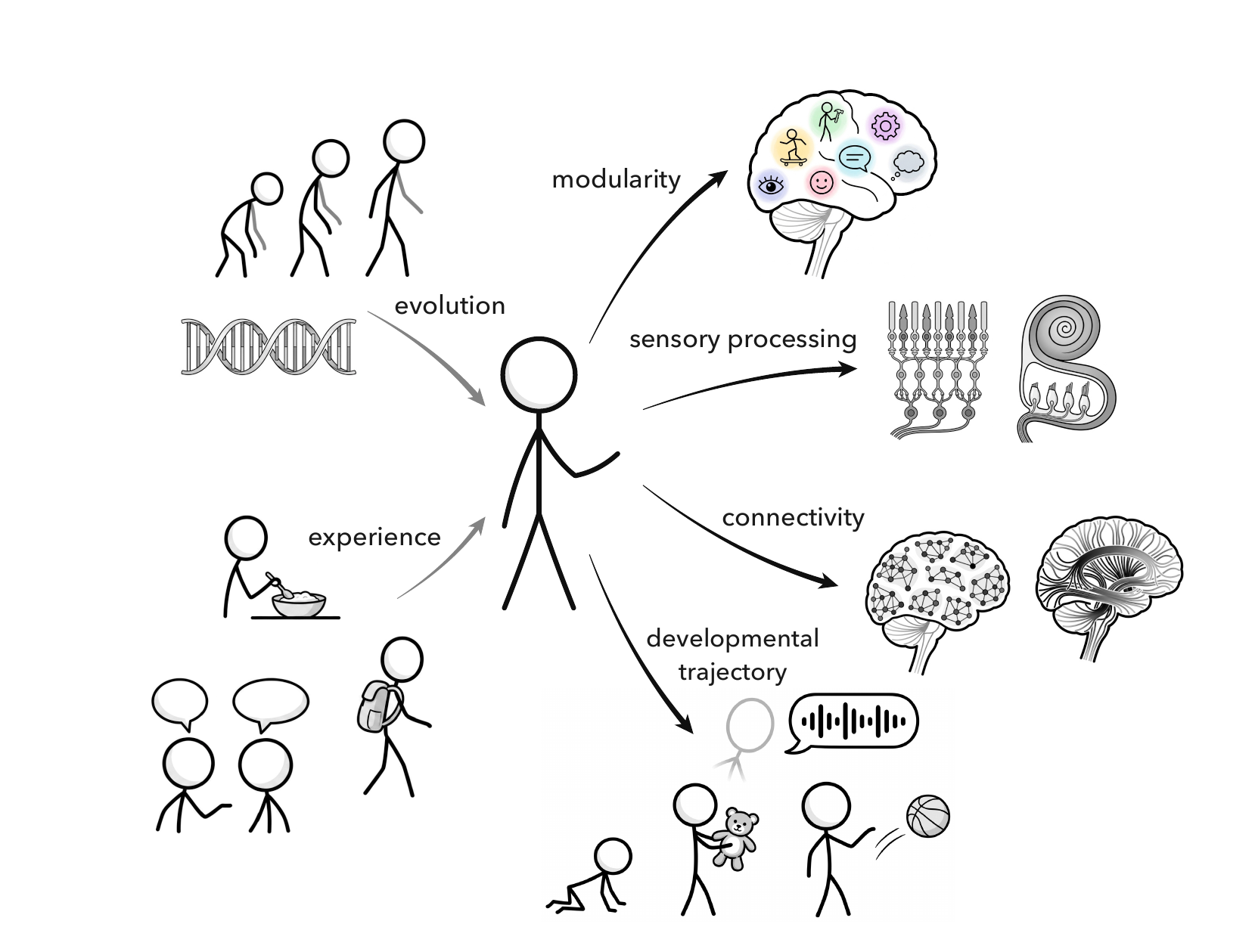}
    \caption{Sources and forms of inductive biases in natural systems. On the left, evolution and lifetime experience act as interacting sources shaping the organism (center). On the right are the four biological forms through which inductive biases are realized: modularity, sensory processing, local and long-range connectivity, and developmental trajectory. \textit{Stick-figure design inspired by \href{https://xkcd.com}{xkcd}; hand-drawn by the author and refined using Nano Banana in Google Antigravity.}}
    \label{fig:teaser}
\end{figure}

This shift in the most popular model architectures reflects a more general trend in the AI community. Model characteristics are not chosen because they relate theoretically to the task to be solved, but rather because, for whatever reason, particular design choices maximize performance. As with the process of biological evolution, the large majority of inductive biases injected into contemporary artificial models are not based on meta-awareness of task constraints or relevance. Consequently, models are evolving through the selective pressure exerted by benchmarks and other performance-related outcomes. Successful models are more likely to persist and transmit their characteristics to the next generation of models, guided by the adaptive behavior of model creators (and Reviewer \#2). Rendering this process even more in alignment with natural evolution, as particular architectures are found to be successful across a range of tasks, they tend to be rapidly adopted by much of the field. Further fueling a shared ``genetic heritage'' across models, many recent advances arise not from training from scratch, but from fine-tuning or other modifications of extant foundation models~\cite{zhang2025peft}. In this way, new models are often constrained to include many of the inductive biases inherited from the original foundation model, much as biological offspring are constrained to the genetic inheritance of their parents. The accrued incremental performance improvements in a model become its inheritance, providing inductive biases for the next generation. Across generations, artificial systems are evolving to incorporate better architectures, constraints, parameters, sampling strategies, etc., for solving specific problems. Thus, in the larger scheme of things, the field of AI is recapitulating selection in natural systems where successfully performing real-world behaviors leads to greater fitness. Even with the massive computational resources (``compute'') available to the world's largest AI labs, evolution holds an enormous head start in discovering task-relevant inductive biases, having shaped brains across hundreds of millions of years and countless organisms through real-world survival (Figure~\ref{fig:teaser}).

While models are improving over time, it is important to note that this process of incremental change in artificial systems is data-driven--a ``blind watchmaker''~\cite{blindwatchmaker}. It doesn't have to be this way. As with earlier DNNs, it is also possible to incorporate theory-driven inductive biases that embody \textit{a priori} assumptions about the structure of the data and environment. Such inductive biases are theory-driven in the sense that they are based on knowledge of environment structure and inferences about how to solve specific tasks. To be clear, inductive biases in natural systems are never theory-driven. They can, however,
motivate theoretical accounts linking those biases to successful task performance (as is standard practice in neuroscience). Moreover, for any given computational theory embodied as a set of inductive biases, neuroscientists and psychologists can run experiments to test their ability to predict the behavior of natural systems~\cite{Marr1982,Krakauer2017} and computational scientists can test their effectiveness for solving the tasks in question. Similarly, even when the goal is only to build artificial systems rather than model the brain, creators of artificial systems, serving as omniscient watchmakers, can leverage the same knowledge in their algorithmic and architectural design choices, feature engineering, and sampling strategies and observe whether these choices lead to better model performance. Against this backdrop, I present two central claims.

First, artificial systems (specifically deep neural networks) \textit{have transitioned into a paradigm in which most inductive biases are data-driven}. That is, these biases are included in a given system because they improve performance, but not because they are understood to do so based on the task itself. Transformers are arguably better performing across a wide range of vision tasks than CNNs, including image classification and image segmentation. However, there is nothing explicit within the Transformer architecture that relates to our understanding, from either visual neuroscience or computer vision, of how these visual tasks are solved. Of course, Transformers can learn similar local spatial representations from scratch, but they do so at enormous cost in training data and computation~\cite{Raghu2021DoVT}. Perhaps a more extreme example is to be found in the toolkit of many PhD students: hyperparameter tuning. Even in the context of a high-performing model, it is typically the case that the model creator will spend many hours adjusting the batch size, learning rate, etc., to optimize model performance. There is rarely any understanding encapsulated within this time-consuming hyperparameter sweep that relates to the to-be-solved task.

Second, natural systems (most saliently human intelligence) \textit{have evolved a multitude of distinct functional subsystems that are separately adapted to solve different tasks}. Critically, each of these subsystems embodies a different set of task-relevant inductive biases. The specifics of these biases, and how they enable task solutions, are captured in nearly 200 years of neuroscientific and psychological theories, which offer a rich vocabulary from which to draw. I claim that contemporary artificial systems stand to benefit, in terms of better performing models and more efficient learning~\cite{Lake_Ullman_Tenenbaum_Gershman_2017}, from leveraging this repository of scientific knowledge.

\section{The Laziness of Modern AI \raisebox{0.2ex}{\scalebox{0.7}{\inlineicon{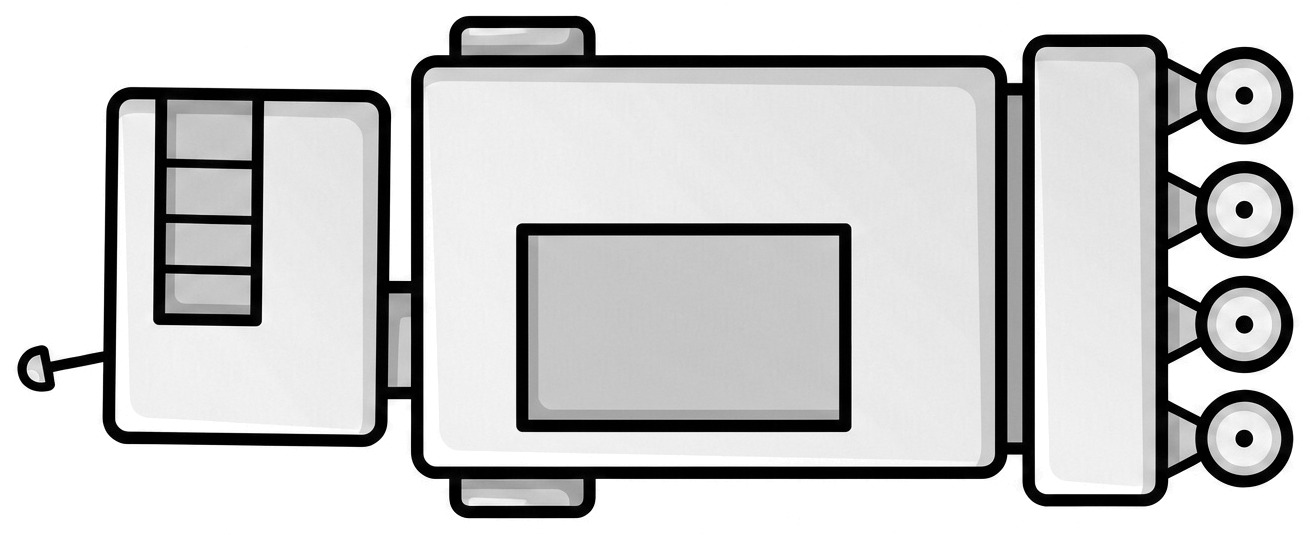}}}}
\label{sec:lazy}

\begin{quote}
\small ``We tried for 50 years to write by hand intelligent programs, but we discovered about a decade ago, that it was actually much easier and much more successful to use machine learning methods to instead train them to become intelligent.''\\
-- Tom Mitchell~\citeyearpar{mitchell_machine_2026}
\end{quote}

As previously discussed, most performance gains in modern neural network models arise not from theoretical insights tailored to specific tasks, but from advances in model engineering and scaling. I refer to this tendency as \textit{methodological laziness}: a reliance on scale as a substitute for principled, task-informed design. Incremental modifications, whether to architecture, training procedures, dataset size, or parameter count, are introduced and retained when they are empirically shown to improve performance. As noted in the recent DINOv3 paper, the authors state that their model ``aims to offer a high level of versatility along two axes, which is enabled by the scaling of the model size and training data''~\cite{siméoni2025dinov3}. This iterative process of empirical refinement echoes the logic of biological evolution: the progressive selection and preservation of changes that improve performance, independent of theoretical insight into why they work.

Such a perspective is closely aligned with Sutton's ``Bitter Lesson''~\citeyearpar{sutton_bitter_2019}, which argues that the most effective AI methods over the long run are those that leverage large-scale computation and general-purpose learning, rather than incorporating human domain knowledge. However, while the Bitter Lesson presciently identified the power of scalable, domain-general methods, it is frequently interpreted as a rejection of task-specific inductive biases. I argue that the existence of intelligent natural systems points to a different interpretation: evolution has already performed an immense search over architectures and constraints, yielding compact, task-relevant inductive biases that make learning robust and efficient. Rather than opposing scale, these biases provide a means of using it more effectively.

\begin{figure}[htbp]
    \centering
    \includegraphics[width=0.5 \textwidth]{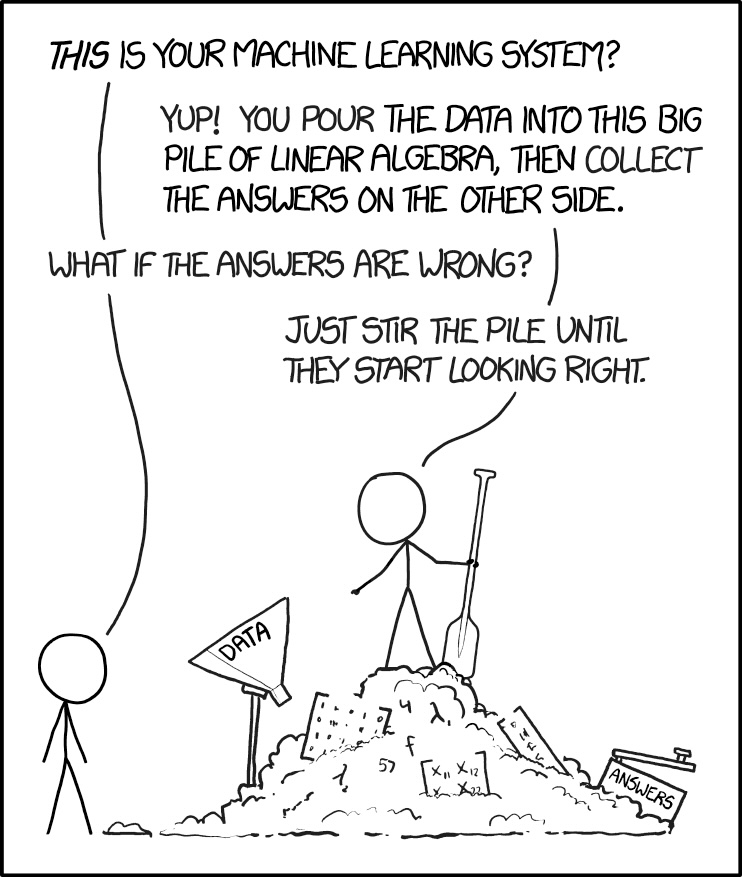}
    \caption{Often cited alongside Sutton's ``Bitter Lesson,'' this XKCD captures the intuition behind methodological laziness: the assumption that scaling data and compute alongside empirical tweaking will uncover whatever internal structure a task requires, without relying on explicit, task-informed inductive biases. \textit{Cartoon by Randall Munroe, \href{https://xkcd.com/1838}{xkcd \#1838}.}}
    \label{fig:pile}
\end{figure}

Concretely, unlike artificial models that can be pretrained on massive datasets before learning to solve downstream tasks, no individual organism can draw directly on its ancestors' lifetimes of experience; instead, evolution has already searched over neural architectures and constraints across generations, distilling effective solutions into genetically encoded inductive biases that constrain and guide learning within each species' ecological niche~\cite{zador2019}. In artificial systems, this evolutionary process is replaced by a comparatively inefficient, trial-and-error scaling strategy, in which larger models and datasets stand in for generations of selective refinement. Yet natural systems have already undergone this optimization, embedding compact, task-relevant priors that make learning rapid and robust. By neglecting these biological constraints, modern AI systems are effectively forced to rediscover them from scratch, consuming vast computational resources to relearn what evolution has already solved.

Under the contemporary ``end-to-end'' training paradigm, models are designed to map directly from raw inputs to complex outputs (such as from pixels to object categories or linguistic tokens to semantic judgments) without explicitly modeling or constraining intermediate representations. The underlying assumption is that, given sufficient data, the network will implicitly discover whatever intermediate structure is necessary for success. Indeed, many foundation models now pursue broad, task-agnostic representations, training to produce ``rich, high-quality visual features that are not biased toward any specific supervision or task''~\cite{siméoni2025dinov3}. In doing so, they intentionally forgo both modularity and explicit task-related inductive biases in favor of ever-larger networks and training datasets.

However, this atheoretical approach does not eliminate inductive biases; instead, it embeds them implicitly in the training pipeline through empirically tuned design decisions (from the scale of image crops in multi-crop augmentation to color jittering, blurring functions, and other data augmentations) that shape what a model learns~\cite{siméoni2025dinov3}. In short, adopting a non-modular architecture does not remove inductive bias; it simply hides it. As \citet{dupouxWhyAISystems2026} convincingly argue, contemporary machine learning goes even further by effectively outsourcing learning itself to an external assembly line of model creators and data scientists who curate datasets, design custom loss and reward functions, and manually stitch together offline stages of pretraining, fine-tuning, and reinforcement learning based on human feedback. Once this human-orchestrated pipeline completes, the model is frozen and learns nothing from ongoing experience, standing in contrast to biological organisms whose innate architectures enable continual learning directly through interaction with the world~\cite{dupouxWhyAISystems2026}.

This contrast between explicit architectural structure and pipeline-engineered biases is illustrated in the shift from convolutional architectures to Transformers. CNNs achieve generalization through inductive biases encoded as explicit architectural constraints, such as local receptive fields and translation equivariance~\cite{LeCun1998,krizhevsky2012imagenet,heDeepResidualLearning2016}. Transformers~\cite{transformers2017}, by contrast, achieve generalization through adaptive inference (context-dependent attention patterns) combined with design-level biases introduced through training regimes such as those used in DINOv3~\cite{siméoni2025dinov3}. This flexibility enables greater task-agnostic versatility but comes at a cost: Transformers are far more data-hungry~\cite{dosovitskiy_image_2021,Raghu2021DoVT} and computationally demanding for visual inputs~\cite{song2026}, while CNNs exploit built-in spatial biases to achieve sample and compute efficiency.

Despite these inefficiencies, state-of-the-art Transformer models clearly demonstrate that, given enough data and compute, they can recover the same representations as found in biologically constrained architectures, such as kernels implementing local contrast normalization or contour detection. But they do so in a roundabout way, sacrificing interpretability and modular reuse of intermediate representations for undifferentiated architectures that prioritize scale over explicit priors. Whether supervised or self-supervised, this approach relies on scale alone to rediscover known computational principles, demanding extraordinary amounts of data, energy, and engineering effort. The escalating resource requirements have created a field in which only a handful of well-funded organizations can train large-scale foundation models~\cite{siméoni2025dinov3}, even as empirical gains from scaling may be plateauing~\cite{meekmodelsshallinherit2025}.

At the same time, there is no question that the scaling paradigm of modern AI has delivered extraordinary practical success--but at a steep conceptual and environmental cost. It is fundamentally inefficient, potentially subject to diminishing returns, and dependent on infrastructure accessible to only a small fraction of the research community. I suggest that a more promising path forward lies in systematically integrating insights from neuroscience, psychology, and classic AI. By incorporating theory-driven inductive biases of proven value into task-specific, modular architectures grounded in decades of theoretical and empirical understanding, we can develop models that are more efficient, robust, interpretable, and sustainable. The next generation of artificial systems need not relearn what natural systems and classic AI already know; instead, they can build upon it.

\section{Inductive Biases in Natural Systems \raisebox{0.2ex}{\scalebox{0.6}{\inlineicon{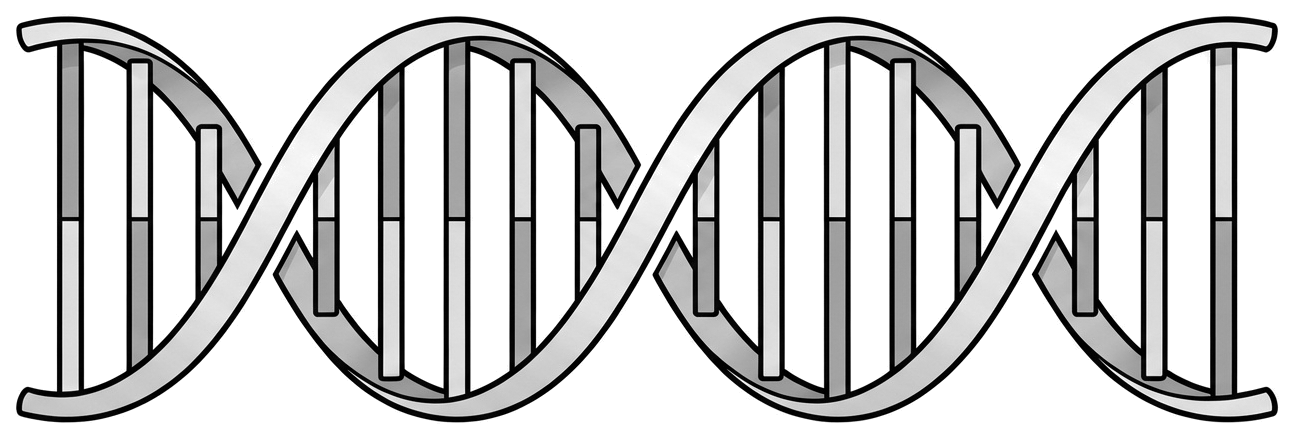}}}}
\label{sec:inductive}

\begin{quote}
\small ``It is a popular fact that nine-tenths of the brain is not used and, like most popular facts, it is wrong. \ldots{} It is used. And one of its functions is to make the miraculous seem ordinary and turn the unusual into the usual.''\\
-- Terry Pratchett~\citeyearpar{pratchett_smallgods}
\end{quote}

While modern artificial systems typically learn their task-relevant functional structure through empirically driven optimization and training from scratch, the mammalian brain begins with structures that target specific functions: an architecture shaped by evolution and shared, with remarkable consistency, across individuals of a species. Genetically encoded inductive biases give rise to distinct computational subsystems that support a wide range of behaviorally grounded tasks and the component mental processes that subserve them (Figure~\ref{fig:teaser}; \citealp{Cisek2022,genomic-bottleneck}). Although there have been longstanding debates about the nature and extent of this specialization~\cite{fodorModularityMind1983a,elmanLearningDevelopmentNeural1993a,gopnik1999scientist}, these debates are orthogonal to my argument: mental and neural architectures are clearly conserved within a species. Whether these conserved architectures directly produce specific behaviors or instead constrain learning systems (e.g., language acquisition mechanisms), they reflect the inductive biases that define a given species: architectures passed from parents to offspring that embody innate behavioral capacities shaped by the joint action of biology and environment. Individuals therefore inherit not only species-specific physical traits but also information-processing and learning mechanisms encoded in the genome. These inherited neural architectures represent a rich set of inductive biases that guide how inputs are processed, represented, and learned~\cite{zador2019}.

These ideas build on a growing body of work exploring how evolution embeds behavioral repertoires in genetic information~\cite{Marcus2004}. The human brain contains roughly a hundred trillion synapses, while the entire genome holds about three billion base pairs~\cite{zador2019}, only a fraction of which relates to neural development. Because the genome is orders of magnitude too small to store a complete blueprint of the brain's wiring, evolution must instead encode compact generative rules for constructing neural circuitry, a principle anticipated by \citet{Simon1962} and formalized in the ``genomic bottleneck hypothesis''~\cite{genomic-bottleneck,zador2019}. This compression may actually be a computational advantage: rather than storing fixed circuits, it forces evolution to preserve generalizable architectural and wiring principles from which specialized computations reliably emerge through experience. Artificial networks passed through a simulated genomic bottleneck can achieve pretrained performance comparable to that of fully trained models~\cite{genomic-bottleneck}. More generally, this framework offers a quantitative bridge between evolution and inductive biases in learning systems, formalizing how evolutionary compression yields compact priors that support complex, adaptive behavior directly or through guided learning.

When expressed through development, these compact priors shape the functional architecture of the brain: modular organization partitions computation into distinct subsystems, sensory pathways implement efficient codes for environmental statistics, and local topographic maps interact with long-range connectivity to downstream systems to guide functional specialization. Moreover, development is not only the passive expression of these structural constraints; it is an additional source of inductive bias. An organism's unfolding sensory, motor, and cognitive capacities determine which data distributions and forms of supervision are available at any given stage, thereby imposing a progression of learning objectives~\cite{smith2018}.

While the genomic bottleneck framework addresses the \textit{why} of inductive biases at a theoretical level, my focus is on their concrete biological instantiations--on \textit{what} these biases look like in evolved brains and \textit{how} they functionally constrain the learning and performance of specific tasks. In doing so, I want to be clear that evolution is not a theoretical ``magic wand'' to be waved whenever we cannot explain how a complex capacity is learned \textit{de novo}; rather, evolution is itself a form of learning~\cite{HARTL2025480}. There is nothing mystical about how biological systems arrive at effective task solutions: over immense timescales and massively parallel experiments across genetic variations within a species exploring different branches of the possible outcome tree, evolution incrementally selects and retains the vast array of inductive biases that enable a species to survive and reproduce (which is, of course, why we end up as humans and strawberries end up as strawberries). Even when the exact evolutionary origin of a neural trait is unknowable \textit{post hoc}, because features can arise as byproducts co-opted for new functions rather than direct adaptations~\cite{gouldspandrels1979}, natural selection remains a primary mechanism for shaping priors. Moreover, when genetics provides only a partial solution, learning within an organism's lifetime can also guide natural selection. That is, if an inherited trait makes an adaptive behavior easier or more reliable to learn, that trait will be favored by selection. In this way, evolution can shape the inductive biases that make learning particular solutions more efficient, without having to specify the behaviors themselves~\cite{hinton1987learning}. The job of neuroscientists and psychologists is to unravel the computations and representations behind these evolved solutions, while decades of classical AI have formalized principled approaches to many of the same challenges. Together, these fields offer a body of qualitative and quantitative theories specifying the inductive biases underlying proven solutions to real-world problems.

\textit{A note on innateness and learning.} Readers familiar with my earlier work on object recognition and perceptual expertise may find it surprising to see me advocating for greater attention to innately specified inductive biases. Across both domains, my own theorizing has consistently favored data-driven learning over rigid built-in structure, arguing for image-based representations to achieve view invariance rather than explicit geometric reconstruction~\cite{tarrImagebasedObjectRecognition1998}, and for flexible, experience-dependent computational mechanisms rather than innate domain-specific modules~\cite{Tarr2000}. Importantly, the perspective presented in this paper extends these views by offering a mechanistic account of how such learning actually works. First, consistent with the genomic bottleneck hypothesis, the biological inductive biases highlighted below are best understood as compact rules and constraints that help guide learning, not as genetically fixed mechanisms. Second, these biases still depend fundamentally on experience; they do not replace learning, but instead structure it so that competencies can be acquired efficiently from limited data.

\subsection{Modularity \scalebox{1.1}{\inlineicon{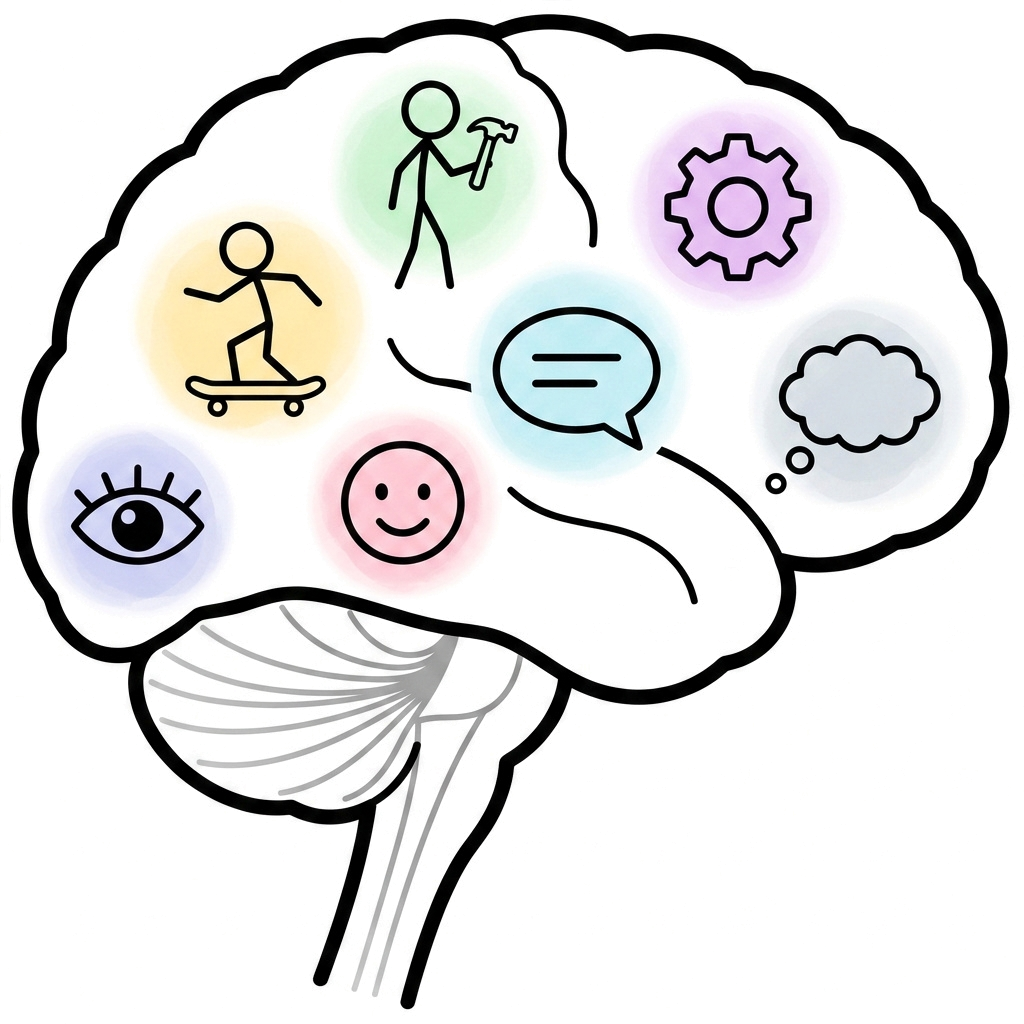}}}
\label{sec:modularity}

\begin{quote}
\small ``Broadly speaking, the human brain is a collection of software hacks compiled into a single, somehow-functional unit.''\\
-- Andy Weir~\citeyearpar{weir_project_2021}
\end{quote}

Few concepts in cognitive neuroscience have proven as long-lasting, or as polarizing, as that of modularity~\cite{fodorModularityMind1983a}. Here, I treat two debates often entangled with modularity (the issues of domain specificity and the nature-nurture distinction) as separable from its core idea of localization of function. In this vein, without endorsing Fodor's view of impenetrable, self-contained modules, I adopt a perspective on modularity that is hopefully less controversial: the core idea of functional specialization, in which spatially localized mechanisms support distinct computational functions (Figure~\ref{fig:teaser}). Within this framework, localized functionality is key to understanding how inductive biases manifest across brain development and maturation. Although the genome encodes the principles that guide these biases~\cite{zador2019}, their expression is realized through the brain's local topography, microarchitecture, and long-range connectivity. Together, these structural constraints give rise to species-typical patterns of functional specialization, including distinct perceptual, cognitive, and learning mechanisms that support the diverse task solutions underlying complex behavior.

The computational and representational principles underlying neurally modular perceptual mechanisms and neural systems have long been the focus of neuroscience and psychology, where theories seek to specify the innate constraints, learning strategies, and computations that give rise to functional mechanisms anchored in specific brain regions and the networks that connect them~\cite{Marr1982}. The earliest empirical evidence for such localization arose from neuropsychology, where focal lesions revealed the selective loss of specific cognitive functions~\cite{Harlow1868,Damasio1994}. From Broca's~\citeyearpar{Broca1861} and Wernicke's~\citeyearpar{wernicke1974aphasische} discoveries of language-related cortices to subsequent studies of visual~\cite{farah_visual_1990} and memory deficits~\cite{scoville_loss_1957}, these cases established a foundational principle: that localized cortical damage can disrupt one mental faculty while sparing others, laying the groundwork for cognitive neuropsychology to reverse-engineer normal functional architecture from patterns of breakdown~(\citealp{Caramazza1986}; though \citealp{plaut_double_1995} showed that selective deficits can also arise in distributed networks). Thus, the cognitive neuropsychologist's objective is to carefully characterize these patterns through both observation and experimentation, thereby providing an account of the processing instantiated in the intact form of the damaged brain region.\footnote{For a very entertaining historical account of the neuropsychology and neuroscience of vision see \citeauthor{Gross1998}'s~\citeyearpar{Gross1998} wonderful memoir.}

Since the advent of scientific neuropsychology, experimental advances, most notably animal neurophysiological recordings~\cite{Hubel1959,lettvin_what_1959} and human functional magnetic resonance imaging (fMRI; \citealp{Ogawa_1992,Haxby_1994}), have only served to reinforce a theoretical paradigm in which localized function remains the predominant organizing principle. This is evident in recent accounts that continue to assign distinct perceptual~\cite{Kanwisher1997}, linguistic~\cite{Binder2009}, or cognitive operations~\cite{Badre2009} to anatomically bounded cortical regions and networks, often refining or validating earlier neuropsychological findings. Along with neuropsychology, these methodological developments have transformed modularity from a conceptual framework grounded in lesion evidence into a quantitative, systems-level science of functional organization. Consistent with this systems-level view, network analyses of structural and functional brain connectivity across species reveal densely interconnected subnetworks linked by sparser connecting hubs, an organization held to promote functional specialization while conserving metabolic energy and brain volume~\cite{spornsModularBrainNetworks2016}. Thus, localization of function remains a central explanatory framework, even as researchers continue to debate the specific computations realized within particular brain regions~\cite{Tarr2000,Kanwisher2000}, but is now understood more dynamically, as regions participate flexibly in networks whose contributions shift with task demands, stimulus properties, context, and experience~\cite{behrmannDistributedCircuitsNot2013}. Even within this more fluid view, functional specialization shaped by inductive biases remains a foundational principle, anchored in both regional selectivity and large-scale neural architecture but expressed with greater plasticity, increased interactivity, and more task-driven recruitment than earlier accounts would allow.

\subsubsection{Implications for Artificial Systems \scalebox{1.7}{\inlineicon{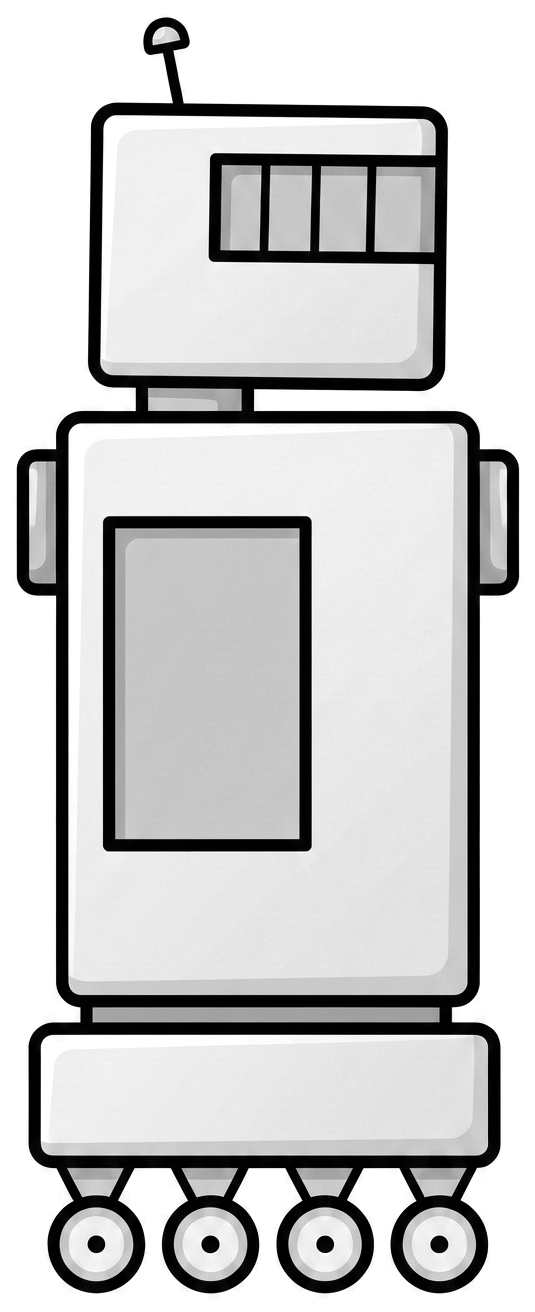}}}

Modularity is not only an evolutionary byproduct of physical constraints; it also enables solutions to computational problems that may be challenging to address within an undifferentiated architecture. In fact, recent theoretical work shows that any agent approaching optimal performance across separate task families develops ``informational modularity,'' preserving the distinctions each task requires~\cite{nayebi2026}. In this way, a system can compartmentalize task representations even when its underlying circuits remain interactive. Critical to the arguments I make in this paper, separating a system into specialized subsystems also allows distinct, task-specific inductive biases to be embedded without interfering with one another or degrading other functions, thus enabling task solutions to be learned more efficiently from less data. In natural systems, this organization enables the genome to encode biases such as specialized sensory pathways (Section~\ref{sec:sensory}), selective connectivity (Section~\ref{sec:connectivity}), and staged developmental schedules (Section~\ref{sec:developmental}) across specific neural structures. Beyond these mechanisms, differentiated computational subsystems are themselves a form of inductive bias in which information is partitioned according to task demands. Together, these biases transform shared inputs into distinct representations for different tasks, or channel a shared representation to multiple downstream systems. At the same time, separating functionality allows individual subsystems to learn specific tasks without cross-domain interference, yet be combined to solve more complex, out-of-domain tasks.

Recent work demonstrates that artificial systems incorporating modularity can realize similar computational advantages, echoing \citeauthor{Simon1962}'s~\citeyearpar{Simon1962} insight that complex systems evolve and scale more efficiently when built from stable, reusable subassemblies. As tasks grow more complex and involve more interacting variables, undifferentiated networks require exponentially more training data, while modular networks exploit task compositionality to improve sample efficiency and out-of-distribution generalization~\cite{BoopathyICLR2025}. Likewise, models that discover reusable task-specific modules can recombine them to solve novel tasks without observing every possible combination during training, succeeding where non-modular models fail~\cite{schug2024discovering}. Pairing neural networks with simple, biologically inspired pressures such as resource constraints and routing costs also allows specialized pathways to emerge that can be dynamically recruited and combined across tasks~\cite{benaDynamicsSpecializationNeural2025,cook2025brainlike}.

Importantly, these advantages are not confined to small-scale models: modular designs are increasingly proving effective even in large-scale systems, where undifferentiated architectures hit practical limits on efficiency, specialization, and continual learning. Sparse mixture-of-experts models, for example, keep shared pathways active across all inputs while routing each input selectively through a small subset of expert subnetworks, expanding capacity and specialization while limiting compute costs~\cite{deepseekai2025deepseekv3technicalreport,olson-etal-2025-probing}. However, in contrast to natural systems, the experts in these models are architecturally identical rather than equipped with task-specific inductive biases, and their functional roles often remain broad unless explicitly shaped through training. Targeted training can overcome this limitation: partitioning a pretrained language model into modules specialized for domains such as language, logic, and social reasoning yields functionally separable subsystems without sacrificing overall performance~\cite{AlKhamissi2026}. Modularity also facilitates continual learning: directing newly acquired knowledge into dedicated memory components, rather than repeatedly updating a single shared weight space, helps preserve plasticity while reducing the risk of catastrophic forgetting~\cite{Dorovatas2026}.

Yet modularity on its own is only a high-level organizing principle. Realizing this kind of functional specialization still depends on the inductive biases that give subsystems their structure and function: how inputs are encoded, how units and regions are connected locally and globally, and how learning unfolds across changing training objectives and diets. In the sections that follow, I examine how natural systems instantiate each of these biases and what they imply for artificial systems.

\subsection{Sensory Systems \scalebox{1.1}{\inlineicon{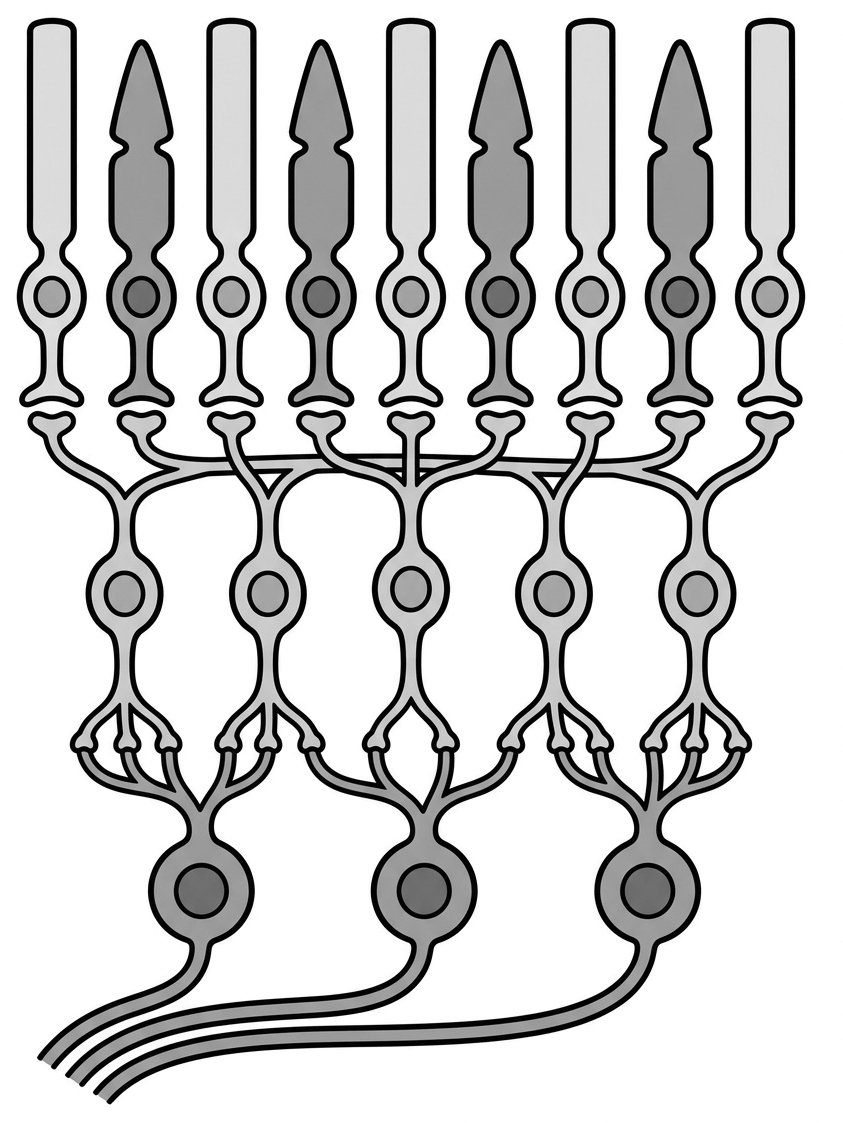}}}
\label{sec:sensory}

Within the space of neural structures, genetically carried inductive biases are instantiated most clearly in sensory systems, where evolution has embedded task-relevant compression, filtering, and structural biases directly into peripheral receptor surfaces. Consider the human retina, a sensory surface composed of about 100~million photosensitive receptors~\cite{Curcio1990}. Although the fovea continues to mature postnatally, the retina's core cell types, architecture, and pathways are largely established before birth without visual experience~\cite{hoon_functional_2014}. As such, the genetically determined organization of the retina is a significant source of inductive biases shaping the visual information presented to downstream systems.

Most saliently, the human retina is connected to the brain by only about 1.2~million neural fibers, corresponding to the axons of retinal ganglion cells~\cite{Jonas1992}. Thus, there is an overall compression of roughly 80:1 from the retinal input image to the signal transmitted to the brain (however, convergence varies across the retina, approaching 1:1 in the fovea). Rather than discarding information indiscriminately, the retina is organized into a precise mosaic and a layered hierarchy, a genetically determined architecture that implements an efficient coding scheme for visual input, transforming light information into compact, decorrelated signals optimized for downstream processing~\cite{barlow_possible_1961,masland_neuronal_2012}. This efficiency arises from local computations that compress and distribute the statistical structure of the input while supporting downstream tasks.

Crucially, these computations are not implemented in a generic or uniform manner, but instead arise from specialized neural populations that are largely in place at birth. Remarkably, there are more than 60 distinct cell types in the mammalian retina that together form functionally differentiated circuits, each playing a specific role in visual processing~\cite{masland_neuronal_2012}. These retinal neurons are organized into processing stages that progressively transform visual input into multiple parallel functional streams, with signals from individual photoreceptors decomposed into a dozen or more distinct pathways and recombined across retinal ganglion cells into as many as 20 functional channels transmitted via the optic nerve to the brain~\cite{masland_neuronal_2012,goldinContextdependentSelectivityNatural2022,virgiliRetinalProcessingNatural2026}. These parallel channels are not arbitrary partitions of the visual world, but rather segregate visual properties, beginning contrast enhancement, color coding, edge detection, and motion detection before signals ever reach visual cortex~\cite{LivingstoneHubel1988,meriganmaunsell1993}.

Two examples illustrate how the retina imposes inductive biases relevant to solving ecologically meaningful tasks. First, classic work appearing in the wonderfully titled paper ``What the frog's eye tells the frog's brain''~\cite{lettvin_what_1959} was motivated by a frustration with the prevailing view of the retina as a passive, camera-like device that merely registered light intensity and wavelength for transmission to the brain. Countering this view, the authors demonstrated that ganglion cells in the frog retina perform complex functional computations at the sensory surface, selectively responding to stimuli such as small, dark, moving objects (``bug detectors''). Thus, downstream visual structures in the frog brain inherit behaviorally relevant feature channels already specialized for distinct ecological functions such as prey capture.

Second, within the primate retina there is a pronounced central-peripheral organization. Cone photoreceptors and their downstream output neurons are packed densely around the central fovea, but drop off in density toward the periphery in favor of rods, which are highly spatially pooled along with the remaining cones~\cite{Curcio1990,dowling_retina_2012}. This non-uniform sampling is not only a biophysical limitation, but rather reflects a solution balancing spatial acuity against computational and metabolic costs. By coupling a high-resolution fovea (supporting fine-grained tasks such as object, face, and word recognition) with a low-resolution periphery (supporting tasks such as motion detection, scene gist, and target selection), natural visual systems allocate high-acuity computation actively across the visual field. Crucially, this foveal-peripheral gradient is already established across the visual hierarchy in newborn macaques~\cite{arcaroHierarchicalRetinotopicProtoorganization2017}, with analogous foveal-peripheral connectivity already present in human newborns~\cite{kampsConnectivityOriginsDomain2020}, and is preserved throughout primate visual cortex. In particular, regions involved in object, face, and word recognition exhibit a foveal bias, while regions involved in scene perception and spatial navigation are biased toward the periphery~\cite{Hasson2002,levy_center-periphery_2001}. Thus, sensory-level biases and long-range connectivity to downstream systems appear to have co-evolved to align sensing with the functional organization of cortex (Section~\ref{sec:connectivity}).

Similar principles extend to other sensory systems. In audition, the mechanics of the sensory surface (the basilar membrane) implement a frequency-selective decomposition of sound, such that different locations respond preferentially to different frequencies, where ``hair cells'' convert mechanical vibrations into graded electrical signals that trigger neural spikes in the auditory nerve. This organization transforms acoustic waveforms into a spatially organized, ``tonotopic'' representation of energy as a function of frequency that preserves the spectral composition of incoming sound, analogous to a bandpass filtering operation or a Fourier transform. Critically, this frequency-based representation is not discarded or relearned at later stages, but is preserved throughout the auditory pathway into primary auditory cortex, where neurons remain organized as tonotopic maps~\cite{moore_introduction_1989}. The inductive biases imposed by the cochlea directly constrain higher-level auditory processing, shaping both representation and computation. As in the retina, this peripheral organization embeds strong priors about the physical world: natural sounds are efficiently represented through overlapping but selective frequency channels that emphasize behaviorally salient spectral features such as harmonics. Moreover, the spatial allocation of frequency sensitivity along the cochlea is markedly nonlinear and evolutionarily tuned to species-specific behavioral demands. In humans, the cochlea represents frequency along an approximately logarithmic place map and exhibits exceptionally sharp frequency tuning relative to several other mammals, together providing fine spectral resolution across much of the frequency range important for speech communication~\cite{sheraRevisedEstimatesHuman2002}. A more striking adaptation is seen in bats that use constant-frequency echolocation calls: their cochleae contain a disproportionately expanded representation, an ``acoustic fovea,'' sharply tuned to the narrow frequency band of the dominant constant-frequency component of their species' calls and returning echoes~\cite{kosslCochlearStructureFunction1995}.

\subsubsection{Implications for Artificial Systems \scalebox{1.7}{\inlineicon{figures/Robot-v2.png}}}

Unlike the retina and cochlea, which perform extensive filtering and compression on physical signals before cortex ever receives them, contemporary models often operate directly on minimally preprocessed inputs, mapping raw pixels~\cite{siméoni2025dinov3,dosovitskiy_image_2021,assranSelfSupervisedLearningImages2023,tschannen2025} or time-domain waveforms~\cite{baevski_wav2vec_2020} to high-level representations or outputs through hierarchical end-to-end optimization (Section~\ref{sec:lazy}). While many audio and speech pipelines rely on spectrogram or cochlear-inspired front-ends~\cite{kellTaskOptimizedNeuralNetwork2018,giordanoIntermediateAcoustictosemanticRepresentations2023}, the contrast is more apparent in vision, where the vast majority of modern architectures omit explicit sensory stages. Although these networks often learn internal representations that partially recapitulate early biological vision, such features are not prescribed by architectural constraints or other inductive biases, but instead emerge implicitly through large-scale optimization~\cite{Yamins2016,krizhevsky2012imagenet,dosovitskiy_image_2021}. As a result, the structure of early-stage processing is learned jointly with the downstream task objective. Even when that objective is broad, for example, object invariance or categorization, early representations are tuned only insofar as they serve that single task, potentially discarding cues relevant to other behaviors. By contrast, biological sensory systems have evolved to split incoming signals into parallel channels, as in the retina and cochlea, supporting multiple downstream computations simultaneously. Moreover, because different representations of the input are better suited to different tasks, some sensory subsystems are shared across tasks while others are specialized, reflecting the joint pressures of multiple behavioral demands and the statistical structure of the environment~\cite{barlow_possible_1961,wang_neural_2019}.

In this vein, a growing body of work demonstrates that embedding explicit, biologically grounded sensory front-ends into artificial neural networks confers tangible advantages in efficiency, robustness, and alignment with human vision. While primate vision relies on non-uniform, foveated sampling, standard CNNs and Vision Transformers process images uniformly at full resolution, incurring high computational costs and exposing models to irrelevant background clutter~\cite{heDeepResidualLearning2016,dosovitskiy_image_2021}. Incorporating high-resolution focal sampling yields gains across architectures: applying peripheral texture-like compression ahead of a standard CNN preserves scene classification accuracy while improving out-of-distribution generalization and robustness to occlusion~\cite{deza2021emergent}, and foveal-peripheral sampling improves encoding models of human visual cortex~\cite{mullerLinkingRetinalSampling2026}. Extending this principle to Vision Transformers, foveated architectures that pair variable-resolution pooling with attention-guided fixations reduce computation while improving adversarial robustness~\cite{jonnalagaddaFoveaTerFoveatedTransformer2022}. Retina-like foveated interfaces, which sample densely at fixation and progressively more coarsely toward the periphery, have also been integrated directly into foundation models such as DINOv3, retaining nearly full-resolution ImageNet accuracy while using far fewer pixels and compute~\cite{blauch2026fovi}. Moving to active, sequential perception, modified Vision Transformers pair foveated glimpses with spatial memory that accumulates dense scene features across fixations and video frames, matching full-frame models on a variety of vision tasks with greatly reduced computational cost~\cite{fryActiveVisionTransformers2026}.

Beyond spatial sampling, other visual front-ends explicitly model early biological computations. Starting in the retina and other subcortical structures that provide input to visual cortex, incorporating fixed computations for color, luminance, light adaptation, and local contrast normalization improves robustness to image corruptions~\cite{Piper2025}. Moving up the hierarchy to primary visual cortex, equipping a CNN's input layer with multi-scale oriented edge filters, simple- and complex-cell nonlinearities, and neural noise improves robustness to adversarial attacks~\cite{dapelloSimulatingPrimaryVisual2020a} and common image corruptions~\cite{baidyaCombiningDifferentV12021}. Combining both of these processing stages yields further gains against adversarial perturbations while preserving strong robustness to image corruptions; this same combination also shifts models trained for object categorization toward a human-like shape bias and produces more biologically aligned early visual responses~\cite{Piper2025}.

A parallel pattern emerges in audition: deep neural networks built with cochlear-inspired front-ends predict human listening behavior and auditory-cortex hierarchies on speech, music, and natural sounds~\cite{kellTaskOptimizedNeuralNetwork2018,giordanoIntermediateAcoustictosemanticRepresentations2023}. Modeling the auditory periphery in greater detail, networks paired with a simulated auditory nerve show that preserving precise spike timing is necessary to match human performance on speech perception and sound localization~\cite{saddlerModelsOptimizedRealworld2024}. Across modalities, however, these benefits incur costs: for example, fixed biologically inspired front-ends can reduce accuracy on non-adversarial benchmarks~\cite{dapelloSimulatingPrimaryVisual2020a} and hurt generalization when tasks fall outside their target domain. Still, biologically grounded sensory front-ends can improve efficiency, robustness, and human alignment without relying on scale alone.

This advantage becomes even more consequential in sensory modalities that are inherently limited in training data. Vision, speech, and language models benefit from billions of digital images, audio recordings, and text documents--enough data to get away with omitting explicit sensory architectures~(Section~\ref{sec:lazy}). However, no comparable web-scale corpus exists for modalities such as olfaction, touch, or proprioception; for embodied systems such as robots, proprioceptive and tactile signals are tightly tied to specific morphologies and physical interactions, making massive offline pretraining challenging. In these data-scarce domains, biologically grounded sensory inductive biases are not only a route to greater efficiency, but may be what enables artificial systems to learn from and use these senses effectively.

Taken together, both biological evidence and recent modeling results show that biologically grounded sensory front-ends act as inductive biases that shape what information is available from the earliest stages of processing. Yet in natural systems, peripheral encoding alone cannot determine high-level function: as discussed next, the organization of knowledge in the brain also depends on the connectivity that routes sensory signals to downstream systems.

\subsection{Connectivity}
\label{sec:connectivity}

Sensory systems provide a clear example of how genetically encoded inductive biases shape neural computation. As discussed above, receptor architectures such as the retina and cochlea embody strong priors that capture both the statistical structure of the world and the transformations required to support ecologically important tasks. These inductive biases constrain what information is available for downstream processing and how efficiently it can be learned. At the same time, sensory processing cannot account for the neural structures that encode higher-order knowledge about the world, nor for the fact that this functional architecture is conserved across individuals within a species.

How then do behaviorally relevant, higher-level structures arise from sensory inputs? While I focus on functional specialization within visual cortex, the same principles appear to apply across the entire mental architecture~\cite{passinghamAnatomicalBasisFunctional2002}. However, visual cortex is particularly diagnostic because of its clear functional specialization for regions of interest (ROIs) that are ``category-selective.'' That is, subregions of broader visual cortex that are preferentially responsive to evolutionarily important categories, including faces, bodies, places, tools, food, and words~\cite{stiglianiTemporalProcessingCapacity2015,hendersonOriginsFoodSelectivity2025}. While category selectivity itself is uncontroversial, its functional significance and origins have been the subject of debate~\cite{Tarr2000,Kanwisher2000}.

At one end of the spectrum, evolutionarily central category-selective ROIs are held to be innately specified, for example, arguing that ``the face system may be largely innate''~\cite{kanwisherFunctionalSpecificityHuman2010}. The view on other category-selective regions, including those responsive to scenes, bodies, tools, and food, is less clear. Nevertheless, because these categories have long been behaviorally relevant over evolutionary time, arguments for some degree of innate specialization have also been advanced~\cite{caramazzaDomainSpecificKnowledgeSystems1998,abbasiGeneticInfluenceLinked2020,mahon2022clinical}. For all such accounts, a central challenge is that they often leave unspecified the mechanisms through which these putatively innate specializations are instantiated, frequently treating category selectivity itself as the primary explanation.

At the other end of the spectrum, category-selective ROIs are held to emerge through experience. That is, category-selective regions for faces, scenes, bodies, tools, and food (and words) all arise through learning over the statistical structure of category experience~(\citealp{Gauthier1999}; \citealp{gauthierExpertiseCarsBirds2000}; \citealp{plautComplementaryNeuralRepresentations2011}; \citealp{PolkFarah1995}). Under this view, localized cortical functions emerge because different regions receive different patterns of sensory input and developmental experience, leading initially similar neural tissue to become specialized for different tasks~\cite{elmanLearningDevelopmentNeural1993a,sur_development_2001}. In one striking demonstration, Sur and colleagues~\cite{surExperimentallyInducedVisual1988,roeVisualProjectionsRouted1992} redirected retinal inputs to the auditory thalamus (a neural relay that normally serves as the primary input channel to auditory cortex) in newborn ferrets. As a result, visual inputs were routed to an intact auditory cortex. Remarkably, rather than developing the one-dimensional tonotopic map of frequency typical of auditory cortex, neurons in the rewired auditory cortex organized into a two-dimensional retinotopic map of visual space and developed visual-like receptive field properties, including orientation selectivity~\cite{surExperimentallyInducedVisual1988,roeVisualProjectionsRouted1992,sharmaInductionVisualOrientation2000}, ultimately even supporting functional visual behavior~\cite{vonmelchnerVisualBehaviourMediated2000}. This result demonstrates that although the genome establishes broad regional and architectural constraints across the brain, within those limits it does not rigidly stamp a patch of neocortex as ``auditory'' or ``visual,'' but rather specifies the upstream input pathways and downstream output projections that sculpt local cortical structure. More broadly, this and other demonstrations of cortical plasticity help motivate a framework in which category-selective visual regions emerge from learning driven by the statistical structure of the inputs available to a given piece of cortical real estate~\cite{Hasson2002,levy_center-periphery_2001,nasr_thinking_2014,Yue2014}. At the same time, in part because these regions correspond to evolutionarily critical domains, even strongly experiential accounts acknowledge pre-existing architectural constraints on the formation of category-selective ROIs. A challenge for these accounts is to specify how experience interacts with learning mechanisms and pre-existing cortical constraints.

Despite their differences, both ends of this spectrum share the same underlying assumption: human mental capacities are shaped by a combination of inductive biases and experience; that is, by nature and nurture. As already discussed, the functional architecture of the human brain emerges as a consequence of highly compressed genetic descriptions of neural circuitry that encode the regularities (inductive biases) governing circuit formation, but not the functional circuits themselves~\cite{genomic-bottleneck}. Within this framework, how do these regularities manifest within cortical systems? As I discuss next, genetically specified local wiring rules and long-range input-output pathways operate at complementary scales, both interacting with experience to organize within-region maps, route them to downstream systems, and help determine finer-grained specializations, such as how category-selective regions emerge and where they sit in visual cortex.

\subsubsection{Local Connectivity 
\scalebox{1.1}{\inlineicon{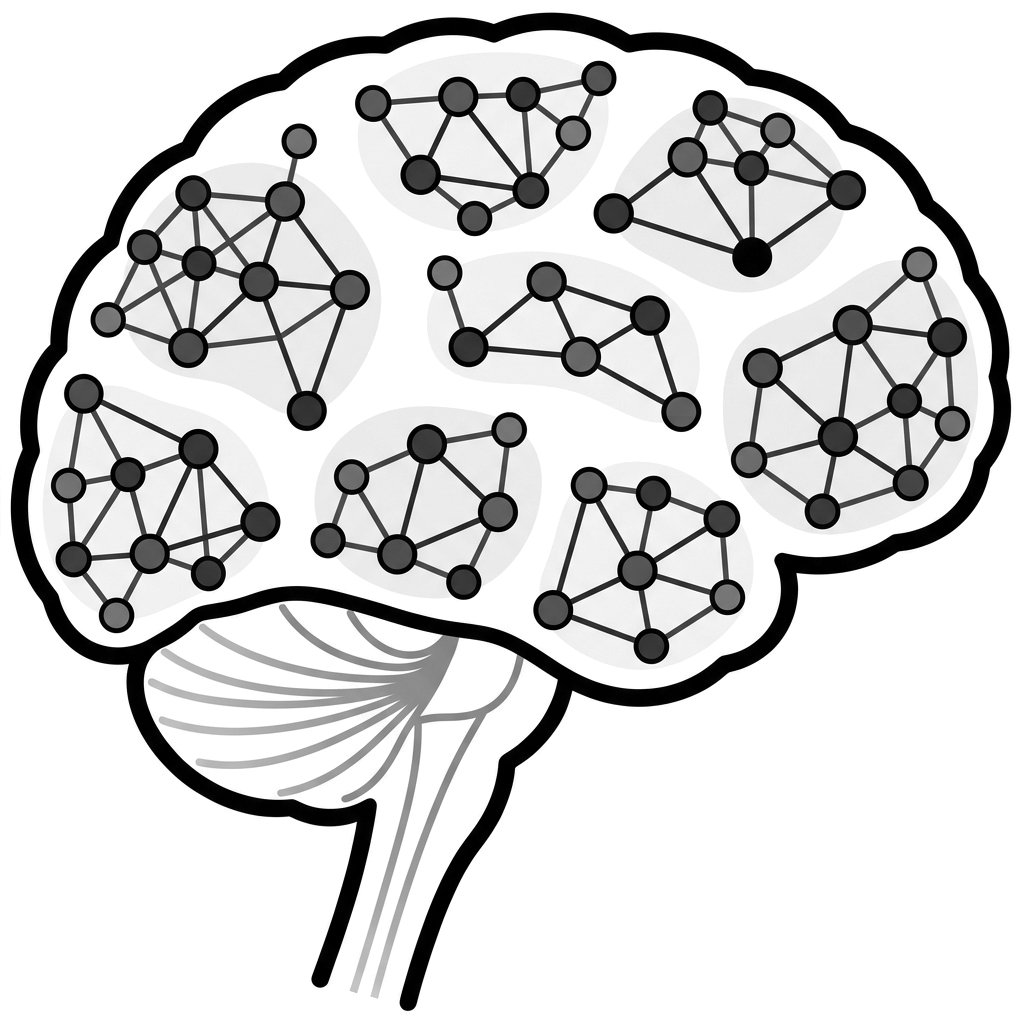}}}
\label{sec:local}

Although domain-general learning from visual experience can produce category-selective units without category-specific supervision~\cite{prince2024a,khoslaHigherVisualAreas2026}, such models do not explain \textit{why} these units become spatially clustered or occupy consistent neuroanatomical locations. One of the most direct routes by which genetics might impose inductive biases is through constraints on local, neuron-to-neuron wiring. Rather than specifying the identity or function of individual cells or explicit local circuits, biases in local connectivity can establish statistical rules, such as making a neuron more likely to connect to nearby neurons. In mammalian neocortex, this wiring is remarkably dense: a single cubic millimeter of cortex contains tens of thousands of neurons and hundreds of millions of synapses, with each neuron forming thousands of synaptic connections, the majority of them local~\cite{douglasNeuronalCircuits2004}. While this local wiring bias is enabled genetically, the functional strength and pruning of individual neuron-to-neuron connections are driven heavily by experience, thereby following the principle that ``neurons that fire together, wire together''~\cite{shatzDevelopingBrain1992a}. This popular description of ``Hebbian'' learning captures the idea that repeated simultaneous or sequential activation of neurons strengthens the connections between them~\cite{hebbOrganizationBehaviorNeuropsychological1949}, thereby creating local functional units~\citep[see also][]{PolkFarah1995}. Not surprisingly, these principles lead to neighboring neurons that tend to exhibit similar functional response properties and local spatial coherence, which conveniently allows cognitive neuroscientists to resolve functionally diagnostic signals with coarse population-level measurements such as fMRI.

Beyond simple spatial proximity, local connectivity biases also organize neurons into microcircuits, specifying, for example, that connections within a cortical column follow a repeated laminar profile linking input, processing, and output layers. In primary visual cortex, local connectivity within and across cortical layers acts in tandem with thalamocortical inputs (projections from the thalamus, the subcortical relay that routes retinal signals to visual cortex) to give rise to well-known features of early vision, including ocular dominance columns and color-responsive blobs. Simulations demonstrate that this activity-dependent refinement of local circuitry, rather than an explicit developmental template, is sufficient to account for the emergence of these functional structures~\cite{oster2023}.

Similar principles may contribute to the topographic organization seen in higher-level cortex, where spatial organization reflects not only retinotopic or tonotopic coordinates, but the clustering of neurons with shared high-level feature or category tuning into contiguous regions, such as patches selective for faces, bodies, scenes, or food in visual cortex~\cite{kanwisherFunctionalSpecificityHuman2010,hendersonOriginsFoodSelectivity2025}, or speech and music in auditory cortex~\cite{norman-haignereDistinctCorticalPathways2015}. Classic neural network simulations established that augmenting error-driven learning with a local, distance-dependent connectivity constraint is sufficient to induce topographic separation of functionally disparate information~\cite{jacobs1992}. Building on this idea, hierarchical, recurrently connected models of visual cortex that penalize connections between units in proportion to their distance from one another naturally develop spatially clustered selectivity, capturing a key aspect of the category-selective organization observed in high-level visual cortex~\cite{blauchConnectivityconstrainedComputationalAccount2022}. Other recent work has demonstrated that adding a topographic penalty (again rewarding local spatial correlation among co-active units, analogous to spatial Hebbian learning) to vision and language models yields brain-like topographic maps while preserving task performance~\cite{deb2025}. Applying this same penalty to auditory models preserves classification accuracy while producing more compact representations and clustered speech- and music-selective components that align more closely with human intracranial recordings than those in models trained without this constraint~\cite{al-tahan2026}.

Together, these modeling results suggest that genetically specified local connectivity constraints, refined by activity-dependent plasticity, can cluster neurons tuned to perceptually similar inputs, though as discussed next, cortical organization reflects an interaction between these local mechanisms and long-range connectivity. Developmental evidence in humans illustrates this interplay: recent awake infant fMRI shows that visual category representations aligned with features learnable from visual input statistics alone have already emerged in human ventral visual cortex well before infants can manipulate objects, locomote, or understand language~\cite{odohertyInfantsHaveRich2026}. At the same time, the fact that these category representations emerge surprisingly early, rather than bottom-up, in high-level visual cortex~\cite{odohertyInfantsHaveRich2026} points to pre-existing, longer-range anatomical connections that bias where category structure develops~\cite{kampsConnectivityOriginsDomain2020}.

\subsubsection{Implications for Artificial Systems \scalebox{1.7}{\inlineicon{figures/Robot-v2.png}}}

Unlike cortex, most contemporary artificial neural networks treat the units within a layer as an unordered list rather than a spatial array: there is no physical geometry or wiring-length cost determining which units are neighbors or how they interact. As a result, functionally related features end up scattered across dense, entangled representations. Recent work demonstrates that lightweight local-connectivity penalties can be integrated into a wide variety of model architectures with minimal compute overhead while preserving competitive task performance~\cite{deb2025,al-tahan2026,prakashTopographicConstraintsDrive2026}. These short-range spatial constraints offer benefits well beyond mimicking brain structure. Across both vision and language models, \citet{deb2025} show that local topography systematically lowers the effective dimensionality of learned representations independently of task accuracy. Reflecting the biophysical efficiency of wiring minimization, these topographic constraints induce sparser weights that increase resilience to pruning and enable spatial downsampling, while pairing effectively with parameter-efficient fine-tuning methods such as LoRA. Crucially, this topographic organization also enhances interpretability: related features and temporal integration windows self-organize into contiguous clusters without requiring \textit{post hoc} sorting, and similar models develop local connectivity patterns~\cite{prakashTopographicConstraintsDrive2026}. This clustering brings the functional localization discussed in Section~\ref{sec:modularity} into artificial networks, concentrating computations in space rather than scattering them across unordered units~\cite{jonas2017}.

A related challenge arises in input processing and token-to-token routing. In standard Transformers, dense, all-to-all self-attention lets every token (whether a word or an image patch) attend to every other, causing computational cost to scale quadratically with the number of input tokens~\cite{transformers2017,dosovitskiy_image_2021}. To address this complexity, several architectures have moved away from uniform all-to-all connectivity to recover efficiency and generalization. For example, Vision Transformers such as Swin restrict self-attention to hierarchical local spatial windows~\cite{liuSwin2021}, while long-context language models such as Longformer and BigBird combine dense local sliding-window attention with sparse global links~\cite{beltagy2020longformerlongdocumenttransformer,zaheerBigBird2020}. Other recent work eliminates direct patch-to-patch attention altogether, routing global communication exclusively through a small set of learned ``core'' tokens while preserving local patch representations, reducing complexity to linear in image size without sacrificing accuracy~\cite{song2026}. A closely related architecture routes patch communication through a set of head-partitioned register tokens, which specialize into reusable, interpretable object parts without part-level supervision~\cite{yang2026ratspatchestalkregisters}. Interestingly, these architectures converge toward the brain's organizational strategy, pairing local processing with sparse, long-range routing.

\subsubsection{Long-range Connectivity \scalebox{1.1}{\inlineicon{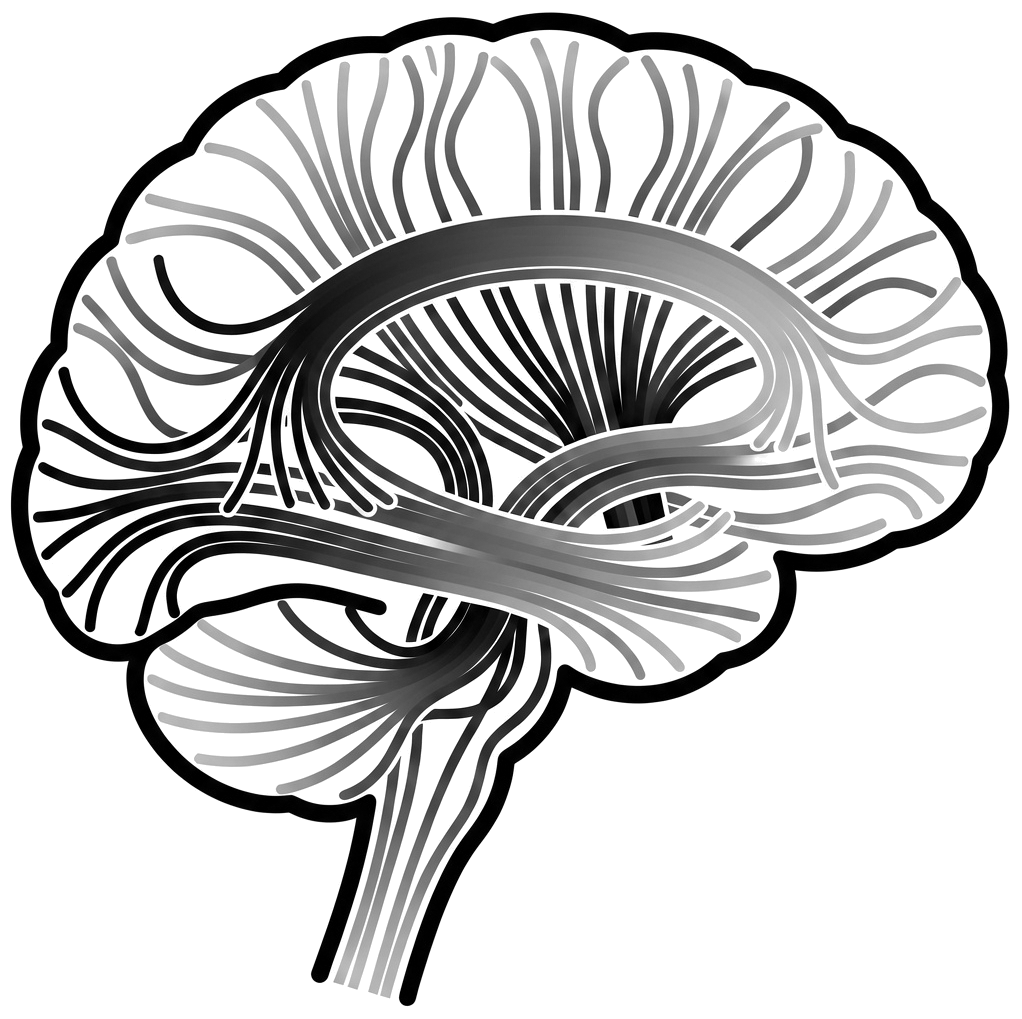}}}

\begin{quote}
\small ``For animals, the entire universe has been neatly divided into things to (a) mate with, (b) eat, (c) run away from, and (d) rocks.''\\
-- Terry Pratchett~\citeyearpar{pratchett_equalrites}
\end{quote}

While local wiring rules can explain how cortical representations self-organize into local maps, they cannot, on their own, fully account for the high-level functional specializations observed in vision, audition, and other sensory systems. In particular, they leave unanswered two fundamental questions: first, how do categories whose exemplars vary widely in visual appearance, such as tools~\cite{mahon2022clinical} or food~\cite{Jain2023,hendersonOriginsFoodSelectivity2025}, come to be learned and represented as spatially coherent neural representations? Second, why do category-selective regions, whether perceptually homogeneous or heterogeneous, reliably occur in the same neuroanatomical locations across individuals?

Answering these two questions requires moving beyond purely local wiring to consider how local feature biases interact with long-range structural connectivity. Broadly speaking, upstream projections and local wiring establish spatially organized biases for low- and mid-level properties. Within visual cortex these include retinotopic eccentricity, curvature, color, and surface texture~\cite{levy_center-periphery_2001,Hasson2002,nasr_thinking_2014,Yue2014,mahon2022clinical}.
Because specific high-level categories correlate with distinct lower-level features (for example, faces with curvature, scenes with rectilinearity, tools with surface texture and material properties, and food with color, surface texture, and material properties), this underlying feature topography provides additional constraint for anchoring category representations in consistent neuroanatomical locations. Moreover, these low- and mid-level feature biases may themselves have been shaped by evolution precisely because they correlate with, and help scaffold the representation of, ecologically critical categories. Yet feature correlations alone still cannot fully account for the phenomenon of category selectivity: in particular, they cannot explain what binds visually heterogeneous items (such as tools or food) into a coherent category rather than a generic texture or color map, nor, for example, why this same functional topography emerges in congenitally blind individuals for spoken words, sounds, and touched objects~\cite{mahonCategorySpecificOrganizationHuman2009,ratanmurtyVisualExperienceNot2020}.

While the need for an additional organizational constraint is most obvious for visually diverse categories such as tools or food, all real-world categories exhibit variability across exemplars, viewpoints, and contexts. Consequently, long-range connectivity to downstream systems is likely to play a role in category formation more widely: it both unites variable visual inputs into a functional equivalence class and, by intersecting with local perceptual feature biases, establishes the conserved topography of high-level visual cortex, accounting for both the relative arrangement of category-selective regions~(\citealp{mahon2022clinical}; e.g., food-selective cortex reliably situated adjacent to face-selective cortex; \citealp{hendersonOriginsFoodSelectivity2025}) and their absolute positions relative to non-visual systems~\cite{mahonWhatDrivesOrganization2011,sayginAnatomicalConnectivityPatterns2012,stiglianiTemporalProcessingCapacity2015,osherStructuralConnectivityFingerprints2016}.

Given its role in organizing the brain into specialized functional networks that enable distinct behaviors, long-range connectivity is a significant source of high-level inductive bias. Physically, this long-range connectivity is realized through myelinated white-matter fiber tracts, often likened to the ``superhighways'' of the brain. If local neuron-to-neuron connections function like the dense local circuitry on an electronic breadboard, white-matter tracts act as patch wires jumping across the board to route information between spatially distant and functionally distinct subsystems. In the visual system, these tracts connect subregions of visual cortex to downstream parietal action regions, frontal control networks, insular and limbic circuits, and language areas. Crucially, diffusion MRI (e.g., DTI or DSI), which can non-invasively map these white-matter pathways across the whole brain in a single brief MRI scan, has enabled twin and developmental studies demonstrating that this white-matter architecture emerges during fetal development alongside peripheral sensory and subcortical pathways (Section~\ref{sec:sensory}), is largely in place by birth, and is under strong genetic control~\cite{abbasiGeneticInfluenceLinked2020,wainbergGeneticArchitectureStructural2024}. These innate developmental programs controlling longer-range connectivity help account for how macro-scale functional architectures are conserved across individuals within a species, while also permitting heritable individual differences in tract density~\cite{thomasReducedStructuralConnectivity2009,wainbergGeneticArchitectureStructural2024}. Although experience throughout infancy, childhood, and adolescence can modify the strength and transmission speed of these connections by altering their maturation and myelination~\cite{Pedersini2023}, experience does not create new long-range white-matter tracts \textit{de novo}; the existence or absence of the wiring itself and the concomitant inductive biases are largely genetically established.

Within the genomic bottleneck framework~\cite{genomic-bottleneck}, these genetically programmed long-range pathways allow evolution to constrain functional architecture without specifying the detailed response properties of individual brain regions. To be clear, long-range tracts do not directly encode high-level functions such as category selectivity. Instead, by routing signals from specific patches of visual cortex to downstream systems supporting distinct behavioral goals, these long-range connections impose strong inductive biases on what each cortical patch learns to represent, particularly when those patches already carry local biases for category-relevant properties such as curvature, color, or surface texture (Section~\ref{sec:local}). Over the course of visual experience, feedback and task demands from downstream systems shape each connected region to promote the visual features that best support the target behaviors~\cite{mahonWhatDrivesOrganization2011,mahon2022clinical}.

Several lines of evidence illustrate how long-range connections sculpt functional specialization in visual cortex. For example, congenital prosopagnosia is a condition in which individuals are born with a lifelong inability to individuate faces despite intact early vision and general cognition. Diffusion tractography in these individuals reveals a degraded white-matter tract connecting face-selective visual cortex to extended face-processing regions in anterior temporal and frontal cortex, with the severity of tract degradation correlated with the severity of the behavioral face-recognition deficit~\cite{thomasReducedStructuralConnectivity2009}. Because this structural disruption is present from birth, it illustrates how genetically imposed long-range connectivity acts as an inductive bias that helps shape and ground the functionality observed in visual cortex.

At a broader systems level, the primate visual system bifurcates into a ventral ``vision-for-perception'' pathway and a dorsal ``vision-for-action'' pathway~\cite{goodaleSeparateVisualPathways1992}, yet everyday behaviors such as tool use require integrating both streams~\cite{mahonWhatDrivesOrganization2011,mahon2022clinical}. While object-directed grasping and manipulation are instantiated in dorsal action cortex, planning and executing a functional grasp requires information about an object's surface texture, color, and material composition, properties computed in specific subregions of ventral visual cortex. Tractography and functional imaging reveal privileged long-range connectivity linking these surface-processing ventral regions directly to dorsal action systems. Because downstream motor systems rely on information carried by these projections to guide object interactions, representations of manipulable tools come to be encoded in the same ventral regions that represent visual surface properties~\cite{mahonWhatDrivesOrganization2011,mahon2022clinical}. Supporting this causal link, lesions~\cite{garcea2019,garceaVisualProcessingManipulable2026} or transient neuromodulation~\cite{lee2019} in dorsal action cortex selectively modulate fMRI responses to tools, while sparing responses to places, within ventral visual cortex. A similar principle extends to food, another visually diverse category whose exemplars vary widely in appearance while drawing on ventral color and surface-texture representations in the service of a shared, ecologically critical behavioral goal~\cite{hendersonOriginsFoodSelectivity2025}. Although graspable foods and manipulable tools both exhibit functional connectivity with dorsal action cortex, visual food preferences in ventral visual cortex are selectively associated with connectivity to distinct downstream regions involved in taste, olfaction, and reward valuation, again illustrating how long-range pathways organize visually diverse categories around different adaptive goals~(\citealp{Gomes2026}; see also \citealp{simmonsPicturesAppetizingFoods2005,averyViewingImagesFoods2021} on visual food cues activating gustatory and reward cortex).

An even more striking example of how long-range connectivity scaffolds the computational architecture of visual cortex is the emergence of the visual word form area (VWFA), a cortical region selective for written letters and words. Written language was invented roughly 5,000 years ago, and widespread literacy has existed for only a few centuries: far too brief a span on an evolutionary timescale for natural selection to have encoded a separate genetic bias for reading~\cite{dehaeneCulturalRecyclingCortical2007,mahon2022clinical}. Yet across literate individuals, the VWFA is reliably observed within a consistent left-lateralized area of visual cortex, adjacent to and partially overlapping face-selective cortex, a territory that receives the high-acuity foveal input required to discriminate both fine facial features and small orthographic forms~\cite{levy_center-periphery_2001,Hasson2002,plautComplementaryNeuralRepresentations2011}. Developmental neuroimaging reveals why word selectivity localizes to this specific patch of left ventral visual cortex: white-matter connectivity linking this region to left-hemisphere language areas~\cite{bouhaliAnatomicalConnectionsVisual2014} is already in place before children learn to read, and an individual child's pre-reading connectivity pattern predicts the cortical location at which the VWFA subsequently emerges with reading acquisition~(\citealp{sayginConnectivityPrecedesFunction2016}; see also \citealp{dehaene-lambertzEmergenceVisualWord2018} on longitudinal VWFA emergence). As reading is acquired, the downstream demand to map fine-grained foveal visual inputs onto linguistic representations locally reinforces the representation of letters and words within this region of visual cortex, leading to the VWFA despite a lack of direct evolutionary imperative~\cite{plautComplementaryNeuralRepresentations2011,sayginConnectivityPrecedesFunction2016}.

Because reading itself cannot be innately encoded, these findings nicely illustrate a general principle: the functional architecture of cognition in natural systems is not rigidly predetermined, but instead emerges from genetically coded inductive biases, expressed through long-range connections, that guide learning toward a consistent organization. At the same time, this example demonstrates that these constraints remain biases rather than fixed mechanisms, preserving sufficient plasticity to support a wide range of behavioral tasks, including evolutionarily novel ones never ``anticipated'' by natural selection. In the adult visual system, for instance, acquiring perceptual expertise with bird species, car models, or novel objects recruits cortical regions associated with face processing when observers must individuate visually similar exemplars~(\citealp{Gauthier1999}; \citealp{gauthierExpertiseCarsBirds2000}; \citealp{Tarr2000}). Thus, genetically constrained connectivity specifies neither categories nor mature cortical representations. Instead, it structures the learning problem by determining how visual inputs can contribute to downstream behaviors, allowing experience-dependent specialization to emerge within a reproducible cortical topology.

In summary, the distinction between local and long-range connectivity maps naturally onto complementary levels of genetic specification within the genomic bottleneck framework~\cite{zador2019,genomic-bottleneck}. Short-range biases, whether laminar wiring patterns, distance-dependent wiring penalties, or spatial smoothness constraints (Section~\ref{sec:local}), provide a compact mechanism for shaping local circuit structure, but appear insufficient to explain larger-scale functional architectures~\cite{mahon2022clinical}. Accounting for this semantically grounded organization depends on additional biases imposed by genetically guided, long-range white-matter pathways that link sensory cortex to downstream systems across the brain. Crucially, specifying these coarse region-to-region pathways requires relatively little additional genetic information, yet has a profound impact on how the brain as a whole functions.

An important caveat, however, is that white-matter connectivity should not be treated as an optimal template to be copied verbatim~\cite{fakhar2026}. Evaluated under any single objective, such as minimal wiring cost or maximal communication efficiency, the connections in mammalian brains are suboptimal, reflecting multi-objective trade-offs among metabolic budget, physical space, reliability, and evolutionary history. Indeed, directly instantiating biological wiring graphs in artificial networks does not always improve performance~\cite{fakhar2026}. As such, duplicating the brain's anatomical wiring in artificial systems risks importing irrelevant biological compromises. A better goal is to abstract underlying computational principles, such as task-guided routing between specialized subsystems, and adapt them to the objectives of artificial architectures.

\subsubsection{Implications for Artificial Systems \scalebox{1.7}{\inlineicon{figures/Robot-v2.png}}}

The connectivity-constrained architecture of natural vision stands in sharp contrast to that of contemporary artificial vision models~\cite{krizhevsky2012imagenet,heDeepResidualLearning2016,dosovitskiy_image_2021,siméoni2025dinov3}, which typically learn distributed representations across shared patterns of activity. In models such as convolutional neural networks and Vision Transformers, semantic information is entangled across dimensions rather than isolated in dedicated subsystems, such that individual units are rarely interpretable in isolation and instead contribute collectively to a shared embedding space~\cite{felRabbitHullTaskRelevant2025a}. In this paradigm, the visual backbone is trained to produce a single, task-agnostic representation that is divorced from specific downstream behaviors, leaving task-specific heads or linear probes to extract relevant features \textit{post hoc}~\cite{radfordLearningTransferableVisual2021,siméoni2025dinov3}. At the same time, in models such as DINO or CLIP, these general-purpose distributed representations have proven remarkably effective at supporting a wide variety of downstream tasks. However, these models achieve this versatility by relying on massive training datasets and compute budgets to pack every potentially useful visual dimension into a single embedding space--a luxury unavailable to biological organisms learning within a single lifetime. Natural visual systems solve this problem through a different architectural strategy. Because subregions of high-level visual cortex are differentially wired from birth to distinct downstream systems, such as motor, navigation, or language networks, those downstream computational demands actively sculpt visual representations during learning. Rather than encoding all information uniformly across a single task-agnostic space, long-range connectivity partitions a shared perceptual substrate into functionally specialized subregions, allowing each to learn rapidly from limited experience by extracting the specific visual information required by its downstream targets. In artificial systems, mirroring this organization means moving beyond an undifferentiated backbone by pre-wiring specialized subnetworks directly to dedicated output heads, allowing specific task objectives to shape perceptual representations more efficiently from limited data.

\subsection{Developmental Trajectory \scalebox{1.1}{\inlineicon{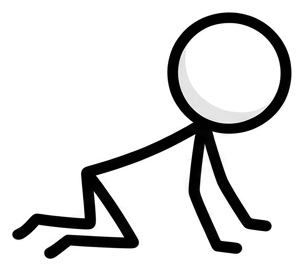}}}
\label{sec:developmental}

A final, underemphasized form of inductive bias in natural systems arises from the temporal structure of development itself. Unlike artificial systems, which are typically trained under a fixed objective with unrestricted access to data, biological organisms acquire competencies under a sequence of changing constraints on perception, action, and supervision. Across cultures and environments, human children progress through a remarkably consistent series of learning stages shaped by the interplay of three factors: unfolding physical abilities (such as the transition from immobility to reaching, crawling, and walking; \citealp{smithDevelopmentDynamicSystem2003}), maturational mental capacities (such as genetically timed critical periods; \citealp{knudsenSensitivePeriodsDevelopment2004}), and evolutionary behavioral imperatives (stage-specific drives governing how children actively explore and interact with the world, such as tracking physical continuity or curiosity-driven object exploration; \citealp{baillargeonInfantsPhysicalWorld2004}). Early in life, limited mobility, immature sensory systems, and the absence of language restrict learning to predominantly self-supervised signals derived from temporal continuity and invariant structure in the environment. As children develop increased motor control, mobility, and social interaction, they gain access to new forms of self-supervision and external supervision, including egocentrically initiated object interactions, functional feedback, contextualization, and, eventually, language-based labeling and instruction. Thus, the genetically driven maturational progression imposes a curriculum over learning objectives, in which later competencies scaffold on top of representations acquired earlier. Crucially, these biases are not merely informational but behavioral and physical: the child's developmental state determines which data distributions and supervisory signals are of interest and accessible at any given time. In this way, development functions as a source of inductive bias by shaping both the order and the form of the objectives under which representations are learned.

This developmental progression resembles ``curriculum learning'' in machine learning~\cite{bengioCurriculumLearning2009}, where training examples are typically ordered from easy to hard. Biological development, however, imposes a stronger constraint: physical and neural immaturities block specific inputs and feedback signals early in life, forcing a fixed sequence of learning objectives rather than just reordering data. A similar distinction was anticipated in classic connectionist work on the ``importance of starting small''~(\citealp{elmanLearningDevelopmentNeural1993a}; though see \citealp{rohde1999}), which demonstrated that neural networks better mastered complex grammatical dependencies when initially restricted to short phrases. Crucially, in human development, this effective curriculum over phrase length is not curated externally, but is internally imposed by the limited working-memory and mental capacities of the young learner, a genetically driven maturational constraint that simplifies the initial learning problem.

More broadly, this principle may help to account for why human infants are born so profoundly altricial (helpless and sensorimotorically underdeveloped) compared to precocial mammals such as ungulates, which are born with nearly mature vision and motor control and can stand, navigate obstacles, and run with the herd minutes after birth~\cite{Piantadosi_2016,versacePriorsAnimalArtificial2018}. While precocial species achieve rapid initial functionality, their ultimate behavioral repertoire remains comparatively narrow. By contrast, human altriciality may confer a computational advantage for flexibly learning complex behaviors: by strictly limiting the infant's initial sensory resolution and motor degrees of freedom, development biases the brain to learn foundational structural invariants before confronting the full complexity of the environment. In vision, for example, ongoing postnatal maturation of the fovea and visual cortex renders early inputs blurry (low spatial frequency), low in contrast, and color impoverished~\cite{brown_contrast_2009}, with spatial acuity improving rapidly over the first year and reaching adult levels in early childhood, while basic color vision emerges within the first few months. Whether this degraded early diet is an adaptation or simply a byproduct of physical growth, mimicking it benefits artificial vision models. Training networks first on low-pass filtered images preserves recognition of blurred faces~\cite{jangConvolutionalNeuralNetworks2021} and improves basic-level object category learning~\cite{jinsi_early_2023}. Gradually increasing contrast and color alongside acuity yields even broader gains, strengthening shape bias, abstract shape recognition, and robustness to corruptions and adversarial attacks compared with full-fidelity training~\cite{luAdoptingHumanDevelopmental2026}.

Beyond reducing the complexity of early sensory inputs, physical and neural maturation sequences the supervisory signals available to the child such that later learning stages are constrained by representations formed earlier. This trajectory begins even prior to birth: while the fetal auditory system receives prenatal exposure to low-pass filtered external sounds in the womb, external visual images are unavailable \textit{in utero}. Instead, before the eyes open, the developing retina generates spontaneous bursts of synchronous activity known as ``retinal waves''~\cite{meister1991synchronous,wong1999retinal}. Several lines of evidence indicate that these waves effectively serve as an internally generated pretraining signal rather than random neural noise. \textit{In vivo} imaging demonstrates that these traveling waves propagate coherently to drive patterned activity across primary visual cortex~\cite{ackmanRetinalWavesCoordinate2012}. Moreover, experimentally disrupting their spatiotemporal structure, while preserving overall firing rates, impairs the refinement of retinotopic maps and eye-specific segregation~\cite{XU2011}. Computationally, the propagating signal forms a locally continuous, oriented boundary that approximates the spatial and temporal correlation statistics of moving edges in natural scenes. Applying Hebbian or temporal-continuity rules to simulated retinal waves is sufficient to bootstrap orientation-selective receptive fields prior to any visual experience~\cite{albertInnateVisualLearning2008,dahneSlowFeatureAnalysis2014}. Extending this principle to contemporary artificial systems, recent work demonstrates that pretraining deep neural networks on simulated retinal waves induces early spatial and spatiotemporal feature selectivity and accelerates subsequent learning of both natural image recognition and natural scene motion prediction relative to random initialization and simple noise baselines~\cite{cappellReWaRDRetinalWaves2023,mayPretrainingArtificialNeural2025}.

Following birth, visual stimulation is provided by the environment; however, a genetically driven schedule of physical and neural development continues to impose a sequence of inductive biases. This maturational progression gates both the inputs that can be sampled and the effective learning objectives that can operate on them~\cite{elmanLearningDevelopmentNeural1993a,smithDevelopmentDynamicSystem2003}. For example, the infant's initial lack of motor control and linguistic capacity enforces an early developmental phase in which learning is predominantly self-supervised. To begin to resolve William James's ``blooming, buzzing confusion,'' the visual system is initially biased to learn which pixels and contours cohere to form invariant proto-objects and visually homogeneous categories~\cite{eyesofachild2020,odohertyInfantsHaveRich2026}. Similarly, the delayed maturation of language processing relative to early sensory and motor systems acts as a temporal bias: because linguistic input initially registers only as a noisy stream of recurring sound patterns, early visual representations are relatively unaffected by top-down supervision.

As emerging mobility and motor control enable infants to actively manipulate their environment~\cite{soska2010}, consolidating stable object representations, the developing system increasingly exploits single-word labels as a supervisory signal. This sequencing biases category learning to bind words to object concepts rather than sensory features~\cite{quine1960word}. Later still, greater interactive agency and syntactic competence enable multi-word phrases as a supervisory signal for learning relational concepts such as verbs, action roles, and compositional structure. Crucially, different neural systems remain plastic for different durations, with sensory pathways stabilizing earlier in development while higher-order cortical networks progress through a sequence of critical periods~\cite{knudsenSensitivePeriodsDevelopment2004,casey_imaging_2005}. As a result, the representations learned during each developmental stage constrain the learning space of the next~\cite{ASLIN2025103124}. In this way, functional specialization in the brain is shaped by innate inductive biases not only spatially through local and long-range connectivity, but temporally through the maturational schedule that governs when and how neural systems learn.

\subsubsection{Implications for Artificial Systems \scalebox{1.7}{\inlineicon{figures/Robot-v2.png}}}

Translating the idea of a sequence of physical and behavioral learning biases to artificial systems suggests that, rather than only sequencing the training diet~\cite{bengioCurriculumLearning2009}, representation learning can be organized as a progressive curriculum over training objectives. Contemporary self-supervised vision systems~\cite{oquabDINOv2LearningRobust2024,siméoni2025dinov3,heMaskedAutoencodersAre2021,assranSelfSupervisedLearningImages2023} and supervised or multimodal systems~\cite{heDeepResidualLearning2016,radfordLearningTransferableVisual2021} each impose distinct inductive biases during training, yet are typically applied in isolation or, at best, learned simultaneously in joint multi-objective regimes where competing representational geometries can interfere with one another~\cite{ranzingerAMRADIOAgglomerativeVision2024a}. Moving closer to a developmental paradigm, recent work on continual multi-teacher distillation demonstrates that a single Vision Transformer backbone can progressively acquire multiple capabilities, starting from self-supervised visual representations and subsequently integrating vision-language alignment. To achieve this progression without catastrophic interference, each stage regularizes learning against a frozen copy of the prior stage's network and introduces dedicated readout heads so that later objectives do not overwrite previously learned representations~\cite{zhaoGRAFTGrowingAgglomerative2026}, a process that echoes how biological evolution conserves inherited circuits while progressively differentiating and elaborating them to support new capabilities~\cite{cisek2019}.

While such approaches rely on separately pretrained models to guide each stage, human maturation concurrently alters both the learning objective and cortical plasticity through shifting sensory, motor, and linguistic constraints. Mirroring this trajectory, a more fully realized developmental curriculum for artificial systems would apply distinct training objectives sequentially during the training of a shared visual backbone. By regulating overlap and layer-wise plasticity across stages, each objective shapes and stabilizes the learning network's representational geometry before the next objective comes online. Within this framework, a training progression moves from innate spatial calibration via pretraining (e.g., using simulated retinal waves; \citealp{cappellReWaRDRetinalWaves2023}) to simple self-supervised visual objectives \citep[e.g.,][]{oquabDINOv2LearningRobust2024,assranSelfSupervisedLearningImages2023}. Such objectives help establish a local feature hierarchy, view invariance, and spatiotemporal continuity that mirror visual learning in infancy. Subsequent stages then introduce category-level supervision \citep[e.g.,][]{heDeepResidualLearning2016} and, ultimately, language-aligned relational objectives \citep[e.g.,][]{radfordLearningTransferableVisual2021}, establishing more robust category boundaries and compositional structure that mirror the acquisition of object-name mappings and phrase-level descriptions of visual events and scenes. Rather than claiming a literal correspondence between specific machine learning objectives and stages of child development, sequencing representational constraints while selectively regularizing earlier layers can reduce objective interference, improve sample and compute efficiency, and strengthen generalization. Even isolating the earliest stages of this progression, such as pretraining Vision Transformers on simulated retinal waves or low-pass filtered inputs prior to natural image recognition, yields faster convergence, improved robustness, and stronger generalization than standard training from scratch or pretraining with noise~\cite{cappellReWaRDRetinalWaves2023,mayPretrainingArtificialNeural2025,luAdoptingHumanDevelopmental2026}.

At the same time, even biologically inspired curricula rely on human guidance to externally specify and schedule each training stage, preserving the divide between training and inference. Natural systems draw no such line: learning is ongoing, requiring a balance between long-term stability and plasticity so that new experiences do not overwrite prior knowledge~\cite{badcockHierarchicallyMechanisticMind2019}. In contemporary AI, there is growing interest in continual learning to address this challenge~\cite{ContinualLearning2017}. Recent work explores local plasticity rules and neuromodulatory mechanisms that dynamically gate learning during deployment~\cite{schmidgallBraininspiredLearningArtificial2024}, and large-scale architectures that pair stable long-term parameters with adaptive test-time memory~\cite{behrouz2025nested}. \citet{dupouxWhyAISystems2026} propose built-in, evolved control mechanisms that allow an agent, like a developing child, to govern its own inputs and learning goals, thereby bridging static offline training and continual learning.

\section{Omniscient Watchmakers \raisebox{0.3ex}{\scalebox{1.2}{\inlineicon{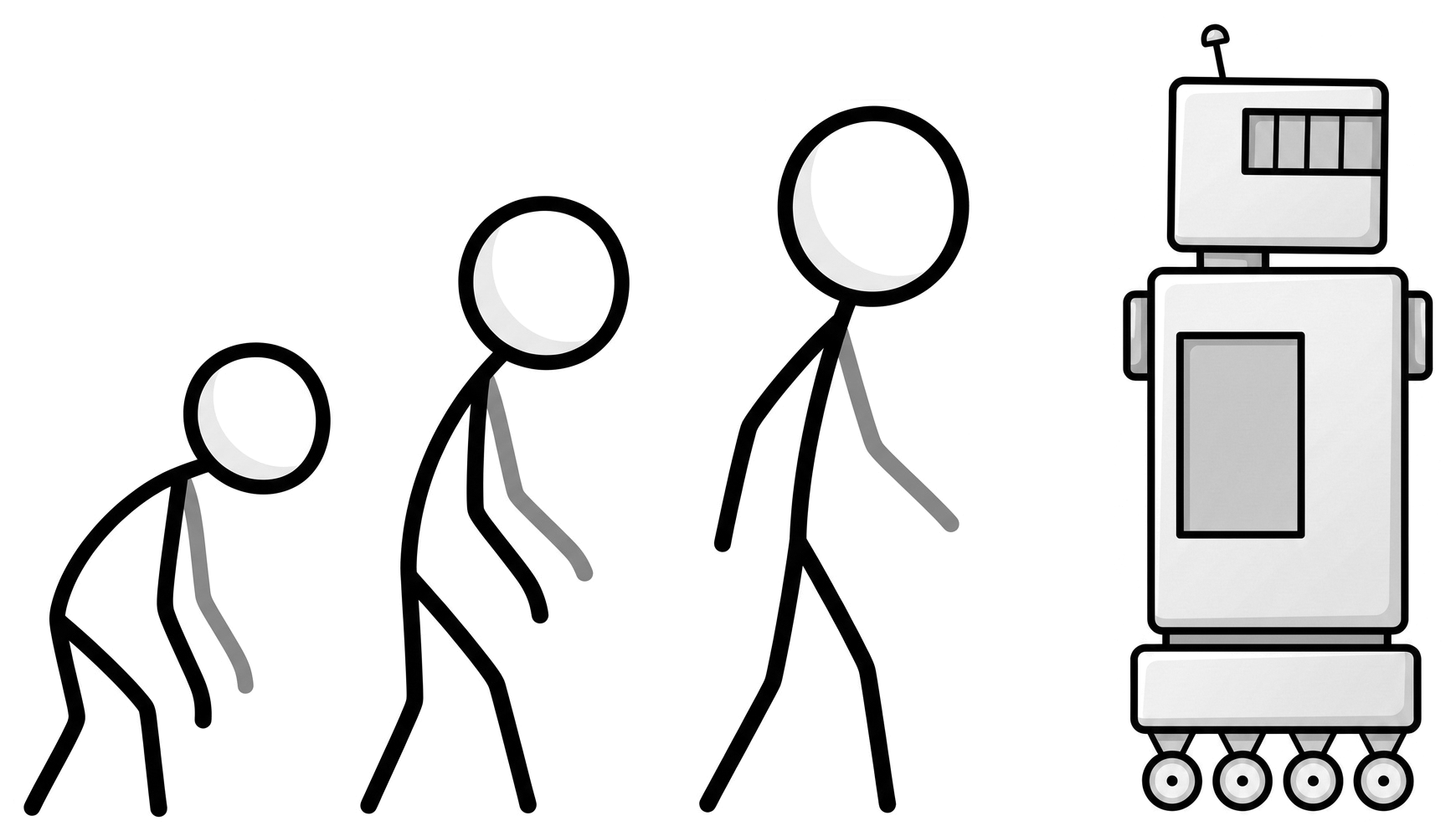}}}}

\begin{quote}
\small ``Real stupidity beats artificial intelligence every time.''\\
-- Terry Pratchett~\citeyearpar{pratchett_hogfather_1996}
\end{quote}

\ldots but artificial intelligence is catching up quickly.

When I started this paper in the fall of 2025, my characterization of ``modern AI'' as narrow and reliant almost entirely on scale seemed reasonable (Section~\ref{sec:lazy}). Even then, my critique was intentionally a caricature of a diverse and rapidly accelerating field. The sheer pace of progress is evident in the exponential increase in conference submissions: NeurIPS~2026 received over 30,000 full-paper submissions, while ICLR~2027 received close to 45,000, more than doubling the previous year's total. Few anticipated this level of explosive growth. Thus, while my original plan was to end this paper by scolding AI for ignoring over a century of brain science, that plan is out the window. Something far more interesting has emerged: contemporary AI has begun rediscovering many of nature's best tricks on its own. With hundreds of thousands of computational ``experiments'' now running in parallel across laboratories worldwide, AI research is beginning to resemble natural evolution, in which millions of organisms simultaneously explore genetic variations over millions of generations. At the same time, large-scale training is becoming less and less task-agnostic: driven by practical pressures around compute efficiency, out-of-distribution generalization, and continual adaptation, model creators are constantly adjusting training diets, objectives, and architectures. In doing so, they are already acting as a selective force, steering artificial systems toward more effective solutions, many of which mirror biological principles.

Emerging theory suggests that this convergence is not accidental. The ``Platonic representation hypothesis'' posits that as neural networks scale across architectures, objectives, and even modalities, their internal representations move toward a shared statistical model of reality~\cite{platonic2024}. Extending this idea across natural and artificial systems, the ``contravariance principle'' holds that while simple problems admit many unrelated mechanisms, harder tasks shrink the space of viable solutions, driving compact, resource-constrained systems toward aligned functional representations even when their underlying hardware differs~\cite{CAO2024101200,yamins2026contravariancetheorystrongalignment}. Consequently, when resource-constrained systems are trained to solve hard tasks, behavioral demands shape the entire processing hierarchy, driving independent systems toward similar functional solutions. More generally, even outside deep neural networks, any two agents that approach optimal performance on the same set of tasks converge on equivalent task-relevant representations~\cite{nayebi2026}. Consistent with this principle, goal-driven deep networks optimized for demanding perceptual tasks develop internal representations that align well with primate cortex~\cite{Yamins2016}.

% Even Transformers, the architecture I critiqued in Sections~\ref{sec:intro} and~\ref{sec:lazy} for shifting away from the explicit biological biases of CNNs, appear to share computational principles with natural systems. Unlike standard convolutional networks, which sum local inputs with fixed weights, Transformers let units dynamically reweight one another according to context, mirroring how cortical circuits compute relationships without extensive long-range wiring. When these convolutional and Transformer architectures are compared under the same topographic constraints discussed in Section~\ref{sec:local}, Vision Transformers uniquely reproduce single-unit, population, and wiring-economy signatures of primate visual cortex while maintaining high task accuracy~\cite{Shah2026TransformerMicrocircuit}. Crucially, this advantage does not depend on Transformers' global connectivity: in the same framework, restricting attention to nearby neighbors performs just as well as unrestricted attention~\cite{Shah2026TransformerMicrocircuit}, confirming that the convergence arises from context-dependent local modulation~\citep[for other alternatives to all-to-all attention, see][]{song2026,yang2026ratspatchestalkregisters}. Thus, an architecture originally engineered to process long sequences in parallel~\cite{transformers2017} may capture core operations of natural neural circuits.

If task-driven optimization and empirical trial and error are already pushing AI toward convergence with natural systems, why not simply let that field-wide search run its course (particularly given the strong financial incentives in place)? The concern is that AI research is narrowing around a single paradigm: scaling large language models. Many contemporary researchers have expressed confidence that further scaling, in tandem with ``LLMs++'' (large language models augmented with multimodal encoders, external tools, and the ability to write code), will drive advances toward general intelligence. In the limit, this kind of search may indeed succeed; human intelligence is arguably proof of what evolutionary selection can achieve. In practice, despite incredible progress, empirical scaling faces diminishing returns~\cite{meekmodelsshallinherit2025}, risks getting trapped in evolutionary dead ends~\cite{gould1989wonderful}, and struggles in data-limited domains (Section~\ref{sec:sensory}). Even basic perceptual capacities such as contour integration approach human-level performance in vision models only after billions of training images~\cite{lonnqvist2025contour}. If such an elementary visual skill takes so many examples to emerge without explicit priors, how likely is it that scale alone will carry artificial systems to human-like general intelligence? At best, relying on scale-driven trial and error looks like an extraordinarily costly and data-hungry path forward.

Yet the dramatic success of LLMs appears to undercut my argument. A decade ago, I would have bet that pure data-driven scaling would work well for perception, but struggle with language, a faculty whose acquisition in humans has long been argued to rely heavily on inductive biases~\cite{pinkerLanguageInstinct1994}. Instead, almost the opposite has occurred: models trained on text have achieved not only extraordinary linguistic competence, but also impressive general reasoning. However, modern LLMs acquire these abilities from trillions of tokens, while a human child masters language from tens of millions of words, a gap of four to five orders of magnitude~\cite{FRANK2023}. Moreover, because human language evolved to convey complex ideas concisely, text compresses the semantic structure of human cognition directly into the training data, meaning that LLMs inherit a pre-digested distillation of human thought rather than reconstructing it from raw sensory input. In this sense, language may be the ultimate inductive bias borrowed from natural systems. Whether language proves to be a ``Rosetta Stone'' for general intelligence, or a rich scaffold that still requires the perceptual, embodied, and developmental priors of natural systems, remains to be seen.

\begin{figure}[htbp]
    \centering
    \fbox{\parbox{0.78\textwidth}{\centering\vspace{1.2em}
        \textbf{Cartoon omitted pending reprint permission}\\[0.5em]
        Sidney Harris, ``Then a miracle occurs'' (``I think you should be more explicit here in step two''), originally published in \textit{American Scientist} (Nov.--Dec.\ 1977).\\[0.4em]
        View at \href{http://sciencecartoonsplus.com/pages/gallery.php}{ScienceCartoonsPlus.com}.
        \vspace{1.2em}
    }}
    \caption{Modern deep neural networks offer candidate computational accounts of ``step two'' in neuroscience and cognitive science, even as their own internal representations often resist interpretation.}
    \label{fig:miracle}
\end{figure}

This paper addresses the question, ``Why should AI care about natural systems?'' More commonly, the arrow has pointed in the other direction, with contemporary AI driving advances in neuroscience and cognitive science by replacing ``step two'' (Figure~\ref{fig:miracle}) with concrete, testable models. Beyond historical touchstones such as convolutions or neural networks themselves, the perspective advanced here points the arrow back toward AI: theory-driven inductive biases grounded in biology give us a way to shortcut evolution, offering a more data-efficient, energy-conserving, and cost-effective path forward. Moreover, a shift toward modular, biologically grounded architectures opens the door to reclaiming decades of pre-deep-learning theory from cognitive science, neuroscience, and artificial intelligence. Formal theories spanning sensory signal processing, perception, language, attention, memory, reasoning, planning, and motor control have often been discarded not because they were fundamentally wrong, but because they did not outperform or fit neatly inside undifferentiated learning models. These principles can be realized as inductive biases within artificial systems, providing a foundation on which learning and scale can build. Through this two-way exchange, we can move beyond empirical trial and error, draw on what natural selection and classical theory have already discovered, and become omniscient watchmakers.

\section*{Acknowledgments}

Thank you to Laurie Heller, Brad Mahon, and Tim Verstynen for insightful discussions and constructive comments on earlier versions of this paper, and to Jacob Prince, Romain Seailles, and Carnegie Mellon's ``SuperLab'' group for stimulating conversations on these topics. This work was completed with sabbatical support from Carnegie Mellon University, INRIA Paris, and CMU~\textbar~Portugal.

\clearpage

\bibliographystyle{apalike}
\bibliography{mybib}

\end{document}